\documentclass{article}

\PassOptionsToPackage{numbers,sort&compress}{natbib}

\usepackage[main,final]{neurips_2026}

\usepackage[utf8]{inputenc} 
\usepackage[T1]{fontenc}    
\usepackage{hyperref}       
\usepackage{url}            
\usepackage{booktabs}       
\usepackage{amsfonts}       
\usepackage{nicefrac}       
\usepackage{microtype}      
\usepackage{xcolor}         
\usepackage[dvipsnames]{xcolor}
\usepackage{booktabs}
\usepackage[table]{xcolor}
\usepackage{makecell}

\usepackage{booktabs}
\usepackage[table]{xcolor}
\usepackage{multirow}

\newcommand{\acc}{\textbf{Acc$\uparrow$}}

\newcommand{\steps}{\textbf{Steps$\downarrow$}}

\newcommand{\accdelta}[1]{\textcolor{green!50!black}{\scriptsize(+#1)}}
\newcommand{\ratio}[1]{\textcolor{green!50!black}{\scriptsize($\times$#1)}}

\usepackage{booktabs}
\usepackage{multirow}
\usepackage{graphicx}
\usepackage[table]{xcolor}
\usepackage{booktabs}
\usepackage{graphicx}
\usepackage{adjustbox}
\usepackage[table]{xcolor}
\usepackage{amssymb}
\usepackage{array}
\usepackage{multirow}
\usepackage[font=small]{caption}

\usepackage{microtype}
\usepackage{graphicx}
\usepackage{subcaption}
\usepackage{booktabs} 
\usepackage{enumitem}
\usepackage{hyperref}
\usepackage{titletoc}
\usepackage{booktabs}
\usepackage{wrapfig}
\usepackage{threeparttable}
\usepackage[table]{xcolor}

\definecolor{randgreen}{HTML}{E6F7DF} 
\definecolor{rightred}{HTML}{FBE3E3}  

\newcommand{\good}[1]{%
  \cellcolor{randgreen}\textbf{#1}%
}
\newcommand{\bad}[1]{%
  \cellcolor{rightred}#1%
}
\usepackage{subcaption}

\usepackage{booktabs}
\usepackage{multirow}

\usepackage{booktabs}
\usepackage{multirow}
\usepackage[table]{xcolor}
\usepackage{array}
\usepackage{siunitx}
\usepackage{booktabs}
\usepackage{makecell}
\newlength{\AccW}    
\newlength{\DeltaW}  
\newlength{\StepsW}  

\newcolumntype{D}{>{\raggedright\arraybackslash}p{\DeltaW}}

\newcommand{\accdrop}[1]{%
  \textcolor{red!60!black}{\scriptsize(-#1)}%
}
\newcommand{\accdropmult}[1]{%
  \textcolor{red!60!black}{\scriptsize(×#1)}%
}
\usepackage{bbm}
\usepackage{graphicx}
\usepackage{subcaption}
\usepackage{enumitem}
\usepackage{amsmath}
\usepackage{amssymb}
\usepackage{mathtools}
\usepackage{amsthm}
\usepackage{multirow}
\usepackage[table]{xcolor}
\usepackage{array}
\usepackage{siunitx}
\usepackage{makecell}
\usepackage[capitalize,noabbrev]{cleveref}
\usepackage{bbm}
\usepackage{algorithm}
\usepackage{algcompatible}
\usepackage{amsthm}
\theoremstyle{plain}

\theoremstyle{definition}

\theoremstyle{remark}

\usepackage{algorithm}
\definecolor{citecolor}{HTML}{0071bc}
\definecolor{cadmiumgreen}{rgb}{0.0, 0.42, 0.24}
\definecolor{cornellred}{rgb}{0.7, 0.11, 0.11}
\hypersetup{
  linkcolor = cornellred,
  citecolor  = citecolor,
  colorlinks = true,
}

\usepackage[textsize=tiny]{todonotes}

\title{Renoise Consistency: Unlocking Efficient Self-Correction for Diffusion Large Language Models}

\author{
  Jihoon Lee$^{1}$
  \quad
  Yeongbin Seo$^{2,3}$
  \quad
  Jaehyung Kim$^{1}$
  \\[0.5em]
  $^{1}$Yonsei University
  \qquad
  $^{2}$University of Toronto
  \qquad
  $^{3}$Vector Institute
  \\[0.3em]
  \texttt{\{jihoonlee98,jaehyungk\}@yonsei.ac.kr}
}

\usepackage{fontawesome5}
\usepackage{xcolor}
\usepackage{hyperref}

\definecolor{softblue}{HTML}{0077CC}
\begin{document}

\maketitle
\vspace{-1.5em}

\begin{center}
\begin{tabular}{@{}l@{}}
\faGlobe\enspace
\textbf{Project page:}
\href{https://jihoonlee9898.github.io/ReCon}
{\textcolor{softblue}{\texttt{jihoonlee9898.github.io/ReCon}}}\\
\faGithub\enspace
\textbf{Code:}
\href{https://github.com/JiHoonLee9898/ReCon}
{\textcolor{softblue}{\texttt{github.com/JiHoonLee9898/ReCon}}}
\end{tabular}
\end{center}

\vspace{1.2em}

\maketitle

\begin{abstract}
Diffusion Large Language Models (DLMs) are being actively explored as promising alternatives to autoregressive models due to their fast and flexible generation capabilities. 
To optimize inference in DLMs, recent studies have proposed a variety of decoding algorithms. 
However, the tendency of these methods to mimic autoregressive generation limits the speed and flexibility of DLMs, while also preventing the methods from fully realizing their potential. Moreover, this rigid approach leads to error propagation, while existing sampling-based correction methods incur prohibitive computational costs.
To overcome this, we propose Renoise Consistency, a novel post-hoc approach that enables effective self-correction by maximizing train--inference consistency and can be applied to any decoding algorithm with a flexible computational budget.
Furthermore, we introduce Adaptive Block Drafting, which leverages consistent internal representations of DLMs to significantly reduce the overall computational cost. When combined, our proposed method achieves up to a 9.00\% performance improvement over the semi-autoregressive baseline, along with a 25.85\% reduction in forward steps. 
\end{abstract}
\section{Introduction}
Diffusion Large Language Models (DLMs) offer a distinct advantage over conventional autoregressive LLMs (ARMs) by flexibly determining both the order and the number of tokens to generate at each decoding step~\cite{llada, blockdiffusion}. 
Recent studies have shown that the choice of the decoding rule is critical for inference quality~\cite{klass, hex, fastandfluent}, motivating a variety of strategies to optimize performance. 
For example, semi-autoregressive (semi-AR) decoding has emerged as a standard, operating in a block-wise left-to-right manner to achieve performance competitive with ARMs~\cite{llada}. 
However, methods in this line of work face a fundamental limitation: they typically enforce position priors (\textit{e.g.}, fixed left-to-right ordering and high-confidence positions first) to boost performance. This constrains the model to a single biased generation path and suppresses the bidirectional nature of DLMs.
Consequently, DLMs become susceptible to error propagation similar to ARMs, where mistakes made at early decoding steps cascade into and degrade all subsequent predictions.

To mitigate this limitation, prompt-based refinement methods~\cite{selfrefine, treeofthoughts, reflexion} have been proposed for ARMs.
While attractive for their post-hoc operation on already-generated outputs and agnosticism to the underlying decoding procedure, these methods incur substantial computational overhead by repeatedly regenerating full sequences.
Since DLMs should process a fixed-length sequence longer than the intended output at every forward pass, this burden becomes prohibitive for DLMs. 
As a DLM-specific alternative, recent works inject revocability directly into the inference procedure~\cite{reMDM,saber,wino,cover}, enabling mid-decoding correction. 
However, these approaches provide limited control over when correction is triggered and often add non-trivial generation cost. 
More crucially, because correction is entangled with the decoding procedure itself, these methods cannot be applied in a post-hoc manner and hence have limited compatibility with other decoding methods.

\begin{figure*}[t]
  \centering
  \includegraphics[width=1.0\textwidth]{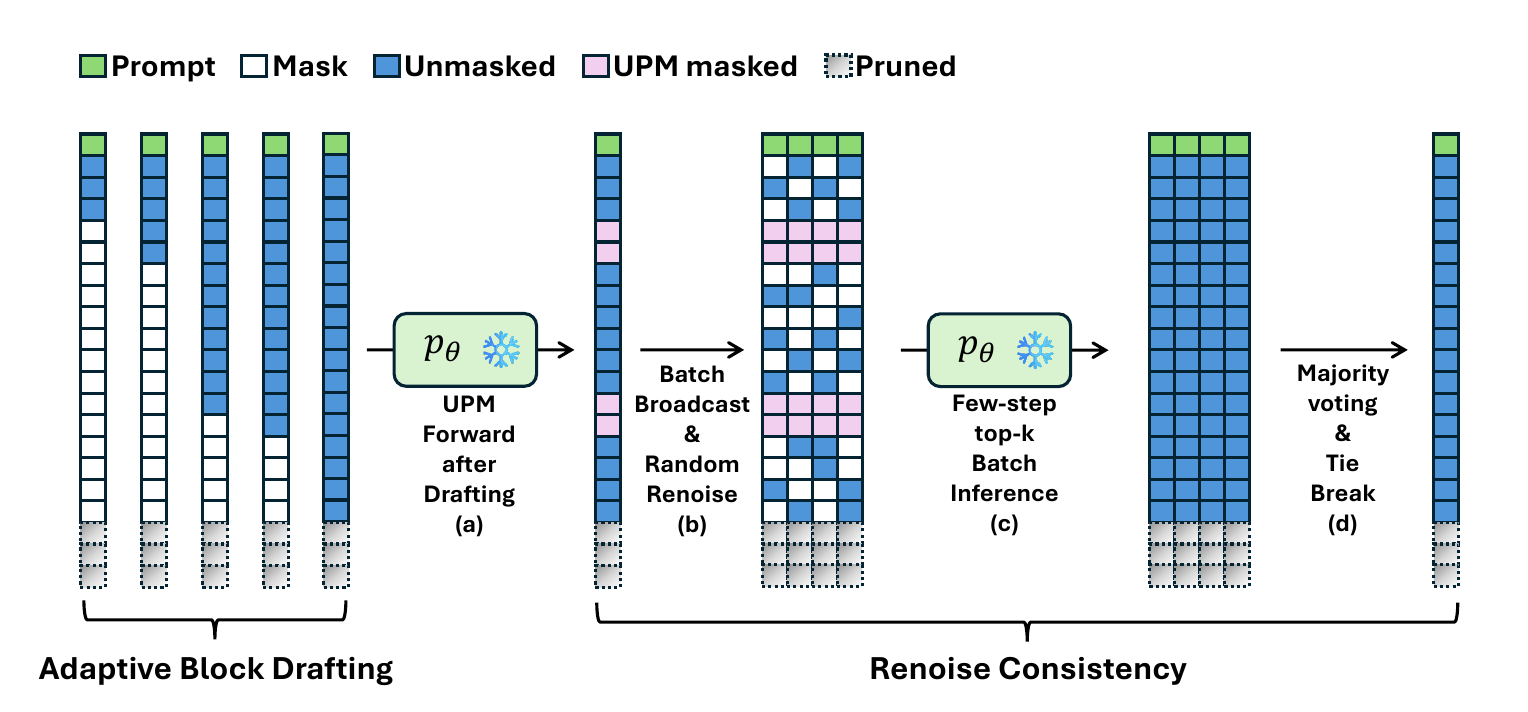}
  \vspace{-0.25in}
  \caption{\textbf{Overview.} Adaptive Block Drafting (ABD) generates the initial draft and can be replaced by any other decoding method; Renoise Consistency (ReCon) then refines this draft post-hoc. (a) \textit{Uncertainty-aware pre-masking (UPM)}: a single forward pass on the draft identifies low-confidence positions to be re-masked. (b) \textit{Batch-level renoising}: we broadcast the draft into a batch and inject diverse random masking patterns, retaining only $\sim$10\% scattered anchor tokens. (c) \textit{Few-step parallel reconstruction}: unlike standard multi-step decoding, we reconstruct all candidates in just a few steps via full-space diffusion without local block constraints, exploiting the DLM’s training objective (Section \ref{sec:4.1}). (d) \textit{Self-consistency voting}: we aggregate the candidates by majority voting, breaking ties with model confidence. Algorithmic details are provided in Appendix~\ref{appendix:algos}.}
  \label{fig:method_overall_detail}
  \vspace{-0.1in}
\end{figure*}

\textbf{Contribution.} In this work, we propose leveraging the full-space diffusion process of DLMs as an \textit{Intrinsic Correction Mechanism}. 
We empirically find that DLMs can rapidly regenerate high-quality outputs from sparse context anchors derived from an initial draft (see Section~\ref{sec:4.1}). 

Building on this observation, we propose \textbf{Renoise Consistency} ({ReCon}), a novel post-hoc self-correction framework tailored to DLMs. 
The key idea of ReCon is to explore diverse alternatives of a given draft within only a few steps, and then aggregate them to yield an improved output. 
Specifically, given a fully unmasked draft, ReCon first identifies low-confidence positions via a single forward pass (\textit{uncertainty-aware pre-masking}) and then constructs multiple re-masked variants by additionally applying random masking, retaining only a few scattered anchor tokens. 
These re-masked variants are reconstructed in parallel through batch-level broadcasting, exploiting the rapid recovery capability provided by scattered anchors with only a few unmasking steps. 
Finally, ReCon derives the final response through self-consistency voting \citep{selfconsistency}.

Next, to further reduce end-to-end latency, we propose \textbf{Adaptive Block Drafting} ({ABD}), which accelerates the initial draft generation without sacrificing output quality. 
To achieve this, we identify a distinct directional pattern in the model's forwarded confidence distribution, which we term \textit{bidirectional inertia}: the tendency of the model’s confidence at each forward pass to decay with distance from the known context. We leverage it to dynamically adjust block sizes and prune unnecessary tail positions during decoding. 
This adaptive scheme allows the model to flexibly determine its preferred output length and block granularity, reducing  computational redundancy. 
By combining ABD with ReCon, our full pipeline achieves superior performance while significantly reducing the total computational budget compared to conventional decoding methods.

We demonstrate the effectiveness of the proposed framework using two state-of-the-art DLMs~\cite{llada, dream} on four reasoning benchmarks~\cite{gsm8k, MATH, arcc, truthfulqa}.
For example, ReCon is post-hoc compatible with existing decoding methods and improves accuracy by up to 7.17\% with only 4.7\% additional forward steps. 
Moreover, when combined with {ABD}, our full framework delivers superior performance, achieving up to 9.00\% accuracy improvement while reducing the overall forward steps by 25.85\% compared to semi-AR decoding. 
Beyond performance gains and step reduction, our framework remains effective even under lightweight configurations, offering a flexible cost-accuracy trade-off: it can be up to 4.64$\times$ faster than Self-Refine~\cite{selfrefine}, while still achieving 11.25\% higher accuracy.
\section{Related Works}

\paragraph{Diffusion large language models. }
Diffusion models have achieved state-of-the-art performance in image generation~\cite{ddpm, ddim}, and recent advances have extended their impact to discrete domains, most notably natural language generation.
Unlike ARMs that generate tokens sequentially, DLMs generate text through an iterative denoising process, predicting the original tokens from a corrupted (\textit{e.g.}, masked or noisy) sequence.
Early studies primarily focused on continuous diffusion–based text generation~\cite{contdlm1, contdlm2, contdlm3}, but these approaches exhibited limitations in scalability. 
Subsequently, masked diffusion emerged as a more promising alternative, as they start to exhibit performance comparable to ARMs of similar scale \cite{llada}.
Moreover, recent works \cite{dlmconvert, dream, fastdllmv2} propose effective methods for converting existing ARMs into DLMs, which indicate that DLM research can substantially benefit from the architectural and representational strengths of ARMs. 

\paragraph{Decoding algorithms for DLMs.} 
A defining characteristic of DLMs is their ability to flexibly determine both the number and positions of tokens generated at each decoding (unmasking) step. 
This flexibility allows decoding for DLMs to adopt the approaches originally studied in ARMs~\cite{CoT,selfconsistency} while also enabling a diverse range of new unmasking rules specific to DLMs.
Representative approaches include methods that leverage extensive diversity in unmasking positions at high computational cost~\cite{hex}, utilize early decoded outputs across steps~\cite{temporal}, exploit inter-step stability differences~\cite{klass}, and re-adjust stride and confidence distributions~\cite{fastandfluent}. 
However, these methods suffer from notable limitations: some incur excessive inference cost~\cite{hex}, others require joint optimization with training~\cite{temporal,fastandfluent}, and some demand dataset-specific hyperparameter tuning~\cite{klass}. 
Moreover, studies that inject revocability during the decoding process~\cite{reMDM,saber} tend to incur additional computations and still suffer from the fundamental limitation of being built on top of AR-mimicking schemes.
\section{Preliminary}\label{sec:preliminary}

We adopt the probabilistic formulation of DLMs commonly used in recent studies~\cite{llada, md4, blockdiffusion, fastandfluent}.
For a continuous time step $t \in [0,1]$, the forward process corrupts a data sequence $x_0$ into $x_t$ by independently replacing each token with a special mask token $\mathrm{M}$ with probability $t$. 
Conversely, the reverse process aims to reconstruct the original tokens from the masked sequence, progressing from a fully masked state ($t=1$) to the clean data ($t=0$).

\paragraph{Training.} 
Under this formulation, DLMs are trained to predict the original tokens for all masked positions in $x_t$ given the corrupted sequence.
Formally, the parametric model $p_\theta(\cdot \mid x_t)$ is trained to replace all masked tokens in $x_t$ with the original tokens in $x_0$ in a single forward pass.
Accordingly, the training objective minimizes the cross-entropy loss over masked positions, normalized by the masking rate:
\begin{equation}
\small
\mathcal{L}(\theta)
\triangleq
- \mathop{\mathbb{E}}\limits_{t, x_0, x_t}
\left[
\frac{1}{t}
\sum_{i=1}^{L}
\mathbbm{1}\!\left[x_t^{i} = \mathrm{M}\right]
\log p_\theta\!\left(x_0^{i} \mid x_t\right)
\right],
\label{eq:loss}
\end{equation}
where $x_0$ is a training sequence of length $L$, $t \sim \mathcal{U}[0,1]$, and $x_t$ is sampled from the forward process.
The term $\mathbbm{1}[\cdot]$ denotes the indicator function, ensuring the loss is computed only on masked positions.

\paragraph{Inference and Semi-AR decoding.} 
During inference, generation begins with a sequence consisting of prompt tokens and $L$ mask tokens, where $L$ is a preset target length.
While the model can theoretically unmask all tokens in a single forward pass, prior works have shown that such one-shot generation often yields suboptimal quality~\cite{llada, hex, fastandfluent}.
To address this, iterative decoding strategies have been proposed to gradually unmask tokens over multiple steps; 
for instance, top-$k$ strategy~\cite{trainfortheworst} only unmasks tokens with the highest-$k$ confidence at each step.

Among them, semi-AR decoding~\cite{llada} has emerged as a standard approach.
It imposes a left-to-right prior by partitioning the target sequence into $N$ disjoint blocks of fixed size $\ell$ (\textit{i.e.}, $N = L/\ell$). 
The $n$-th block is defined as indices $\mathcal{B}_n = \{i \mid (n-1)\ell < i \le n\ell\}$ and decoding proceeds block-by-block; 
at the $s$-th decoding step processing the $n$-th block, the input $x_s$ consists of: (1) fully unmasked past blocks ($\mathcal{B}_{1:n-1}$), (2) the currently active block ($\mathcal{B}_n$) which is partially masked, and (3) fully masked future blocks ($\mathcal{B}_{n+1:N}$).
Then, given $x_s$, the model predicts the probability distribution over the vocabulary $V$ for the current block; for each position $i \in \mathcal{B}_n$, the model estimates the token $\hat{x}_0^i$ and its associated confidence $\mathrm{conf}^s_i$:
\begin{equation}\label{eq:semiAR}
    \hat{x}_0^i = \arg\max_{v\in V} p_\theta(x_0^i=v \mid x_s), \quad i \in \mathcal{B}_n,
\end{equation}
where $\mathrm{conf}^s_i := p_\theta(x_0^i=\hat{x}_0^i \mid x_s)$.
Based on these confidence scores, a subset of tokens in $\mathcal{B}_n$ (\textit{e.g.}, top-$k$ highest confidence tokens~\cite{trainfortheworst}) is unmasked to update the state to $x_{s+1}$.
This process repeats until $\mathcal{B}_n$ is fully generated, after which decoding moves to the next block.

While semi-AR decoding is widely adopted~\cite{llada,klass,fastdllmv1,hex,saber}, this approach incurs heavy computation by processing the full length-$L$ sequence at every step and lacks flexibility due to fixed block sizes. Although these limitations have been prevalent in prior work, we show in Table~\ref{tab:recon_ablation}a that they can be alleviated by leveraging the hidden mechanism of DLMs identified in Section~\ref{subsec:Adaptive Block Drafting}.

\section{Method: Efficient Self-Correction and Drafting in DLMs}\label{sec:ReCon}

\subsection{Motivation: Few-step Reconstruction in DLMs}\label{sec:4.1}

\begin{figure}[t]
    \vspace{-4mm}
    \centering

    \includegraphics[width=0.45\columnwidth]{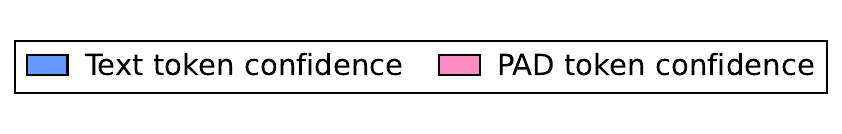}
    \vspace{-6mm}

    \begin{minipage}[t]{0.49\columnwidth}
        \vspace{0pt}
        \centering
        \phantomsubcaption\label{fig:recon_no_draft}
        \includegraphics[width=\linewidth]{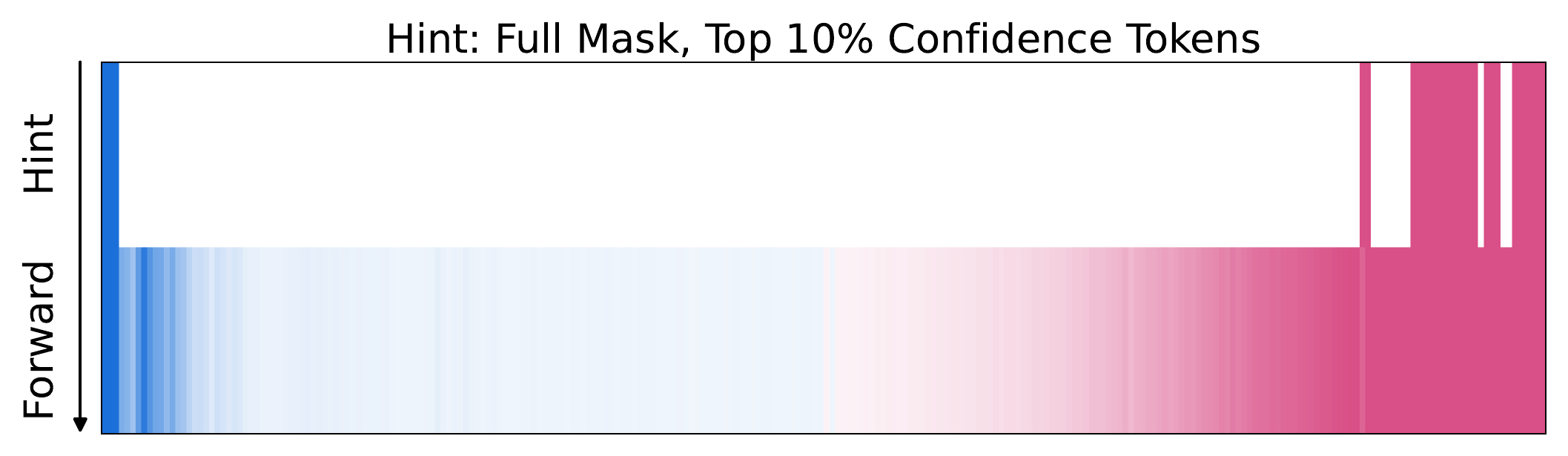}
    \end{minipage}
    \hfill
    \begin{minipage}[t]{0.49\columnwidth}
        \vspace{0pt}
        \centering
        \phantomsubcaption\label{fig:recon_ours}
        \includegraphics[width=\linewidth]{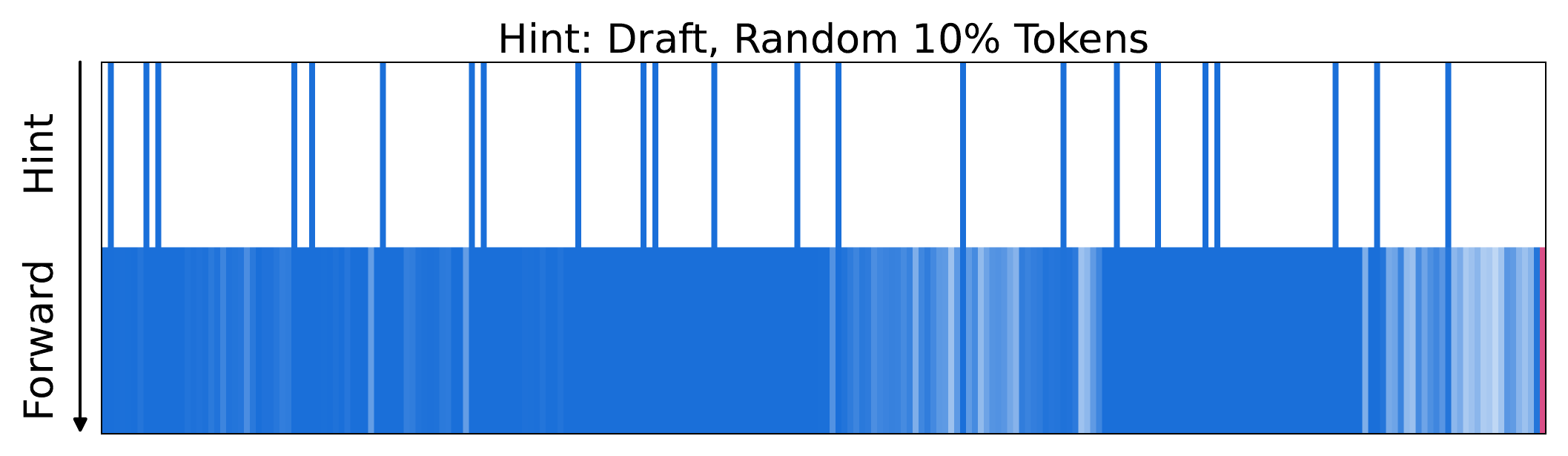}
    \end{minipage}

    \caption{\textbf{Effect of context initialization and evenly scattered hints on parallel decoding.}
    The key to parallel decoding is context initialization.
    \textbf{Left}: Forwarded confidence distribution with high-confidence hints from the early context.
    Since most of the center of the output window has low confidence, parallel decoding fails.
    \textbf{Right}: Forwarded confidence distribution with draft hints.
    With evenly distributed hints across the entire output space, the overall forwarded confidence becomes high, allowing parallel decoding to succeed in only a few steps.
    }
    \label{fig:combined}
    \vspace{-0.1in}
\end{figure}
The training objective of DLMs (Eq.~\ref{eq:loss}) implies that if the unmasked tokens (\textit{i.e.}, anchor tokens) are uniformly scattered and drawn from the training distribution, then reconstructing the remaining masked tokens in a single forward pass is precisely what the model has been trained to do. 
However, current left-to-right inference paradigms (e.g., semi-AR) construct contexts concentrated on one side, deviating from this training distribution and thus requiring heavy refinement steps (e.g., 128) to compensate. Accordingly, by constructing scattered anchor contexts at inference time, generation can be brought closer to the training setting, reducing reliance on costly multi-step refinement.

\begin{wraptable}{r}{0.48\columnwidth}
\centering
\vspace{-3.5mm}
\caption{\textbf{Recovery success rate.}
Success rate of restoring GSM8K outputs that were initially correct, after aggressively remasking 90\% of tokens either uniformly at random or from the right side, followed by denoising with only a few forward steps.}
\label{tab:remask_gsm8k}
\scriptsize
\setlength{\tabcolsep}{10.0pt}
\renewcommand{\arraystretch}{1.08}
\begin{tabular}{c cc}
\toprule
Forward steps & \textbf{Uniform Random} & Right Side \\
\midrule
1  & \good{64.57\%} & \bad{26.50\%} \\
5  & \good{86.56\%} & \bad{31.40\%} \\
10 & \good{89.21\%} & \bad{48.28\%} \\
\bottomrule
\end{tabular}
\end{wraptable}

To empirically validate this implication, we conduct a controlled experiment using \texttt{LLaDA 8B Instruct}~\cite{llada}. 
Given a fully decoded sequence, we re-mask 90\% of its tokens at uniformly random positions and test whether the model can reconstruct the original prediction in a few forward passes. 
To ensure that the source sequences are close to the model's training distribution while preserving sample quality, we use only outputs that the model originally generated correctly. 
Surprisingly, the model successfully recovers the original prediction at a high rate even under this aggressive re-masking ratio (Table~\ref{tab:remask_gsm8k}). 
To investigate whether this recovery property is specific to uniformly scattered contexts, we also apply right-side re-masking (masking the rightmost 90\% of tokens) to the same examples. 
In contrast to uniform re-masking, recovery largely fails under this setup. 
This contrast confirms that efficient few-step self-correction is feasible when the pattern of anchor tokens resembles the context patterns observed during training, and that resolving train-inference mismatch is therefore key.

A natural follow-up question is whether anchor tokens must come from a fully generated draft, or whether intermediate decoding states could suffice. 
To answer this, we evaluate several anchor construction strategies based on early decoding states. 
As shown in Figure~\ref{fig:combined} and Table~\ref{tab:analysis_hint_majority}, all such strategies fail to reconstruct reliably, indicating that self-correction via intermediate DLM states is inherently suboptimal from a robustness perspective.


\subsection{Renoise Consistency for Efficient Self-Correction in DLMs}\label{sec:4.2}

Motivated by the observation in Section \ref{sec:4.1}, we propose \textbf{Renoise Consistency} (ReCon), a post-hoc self-correction framework that refines an initial draft via two principles: \textit{renoising} the draft to obtain diverse but recoverable candidates, and \textit{aggregating} them through self-consistency voting.
Let $\hat{x} = (\hat{x}^1, \ldots, \hat{x}^L)$ denote an initial draft sequence generated by any decoding method (\textit{e.g.}, semi-AR, Eq.~\ref{eq:semiAR}). 
ReCon refines $\hat{x}$ through the following three steps, illustrated in Figure \ref{fig:method_overall_detail}.

\paragraph{Step 1: Uncertainty-aware pre-masking (UPM).} 
First, we identify and mask potentially incorrect tokens in the draft $\hat{x}$. 
We leverage the observation that DLMs assign low confidence to erroneous tokens when conditioning on the full context (Appendix~\ref{app:u2u qualitative}).
Specifically, we perform a single forward pass on the fully unmasked $\hat{x}$ to compute the probability $p_\theta({x}^i=\hat{x}^i \mid \hat{x})$ for each token position $i \in [1,L]$. 
We then mask the tokens with the lowest confidence scores (bottom-$u$ tokens):
\begin{align} \small \hat{x}^{i}_{\text{masked}} = 
\begin{cases} \mathrm{M}, & \text{if } i \in \mathcal{I}_{\text{uncertain}}, \\ \hat{x}^{i}, & \text{otherwise}, \end{cases} \label{eq:u2u} \end{align}
where $\mathcal{I}_{\text{uncertain}}$ is the set of indices corresponding to the bottom-$u$ confidence scores. 
This step ensures that likely errors are targeted for regeneration.

\paragraph{Step 2: Batch-level stochastic re-noising.} 
To induce diversity, we broadcast the pre-masked draft $\hat{x}_{\text{masked}}$ into a batch of size $N$. 
For each sequence in the batch, we apply additional uniformly random masking to cover $P\%$ of the tokens (we fix $P=90$ in all experiments; for the ablation study on $P$, see Table~\ref{tab:renoise_ablation}), ensuring that the indices in $\mathcal{I}_{\text{uncertain}}$ remain masked.
Formally, for the $n$-th sequence in the batch ($n=1,\dots,N$), we generate a binary mask $m_n \in \{0, 1\}^L$ such that $\sum_i m_n^i \approx \lfloor (P/100)L \rfloor$ and $m_n^i=1$ for all $i \in \mathcal{I}_{\text{uncertain}}$. 
The re-noised state is then set to $\mathrm{M}$ where $m_n^i=1$.
This heavy re-masking forces the model to explore diverse reconstruction paths, while the remaining anchor tokens keep candidates grounded to the original draft's semantic content.

\paragraph{Step 3: Few-step reconstruction and selection.} 
We reconstruct the $N$ distinct re-noised sequences in parallel using a highly accelerated diffusion schedule. 
Unlike standard generation, we employ a Top-$k$ unmasking schedule~\cite{trainfortheworst} over a small number of steps (\textit{i.e.}, unmasking a large number of tokens at each step). 
This aggressive reconstruction is justified by our finding in Section \ref{sec:4.1}; when DLMs are conditioned on uniformly scattered anchor tokens, only a few steps are sufficient to reconstruct because the input distribution closely matches the training distribution.
Specifically, at each step, we unmask $k$ tokens with the highest confidence, where $k$ is determined by evenly distributing the $P\%$ masked tokens across the entire decoding steps.
Finally, we select the optimal response using a consistency-based majority voting rule. 
We group identical final predictions and choose the representative from the largest group that has the highest model confidence.

\paragraph{Rationale.} 
ReCon is grounded in a principle of \textit{train–inference consistency}. 
Conventional AR-style decoding methods generate from contexts concentrated on the left, which fundamentally diverges from the uniformly scattered contexts that DLMs are trained on (Eq.~\ref{eq:loss}).
To compensate, conventional inference relies on hundreds of generation steps for sufficient output quality (\textit{i.e.}, few unmasked tokens per forward pass).
ReCon instead constructs candidates whose context distribution directly matches training: by uniformly re-masking an already-generated draft, ReCon makes each candidate input approximate the scattered-context distribution seen during DLM training, enabling high-quality reconstruction in only a few steps. 
Table~\ref{tab:analysis_hint_majority} and Appendix~\ref{app:hint_comparison} quantitatively and qualitatively demonstrate the effectiveness and robustness of this post-hoc re-masking, respectively; Table~\ref{tab:renoise_ablation} shows that a high renoising rate simultaneously maximizes diversity and robustness of generated candidates.

\begin{figure}[t]
    \centering

    \begin{minipage}[t]{0.44\columnwidth}
        \vspace{0pt}
        \centering
        \includegraphics[width=0.95\linewidth]{Figures/legend.pdf}\par
    
        \includegraphics[width=0.95\linewidth]{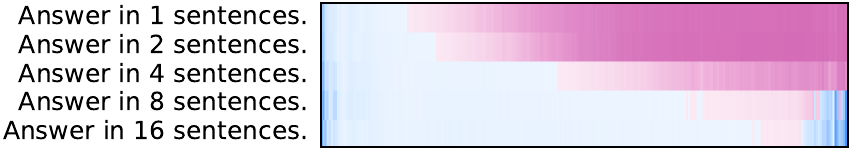}
    \end{minipage}
    \hfill
    \begin{minipage}[t]{0.52\columnwidth}
        \vspace{8pt}
        \centering
        \includegraphics[width=0.95\linewidth]{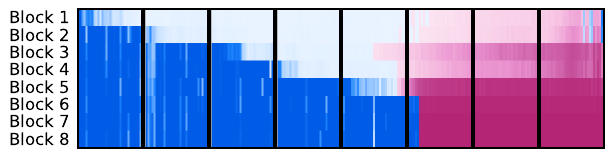}
    \end{minipage}

    \caption{\textbf{Hidden sequence-level information in confidence distributions.}
    \textbf{Left}: Confidence distribution at the \textit{very first forward} step when ``Answer in N sentences.'' is appended to the prompt of a sampled instance from GSM8K. The model's preferred output length is already implied at the first forward step.
    \textbf{Right}: Confidence distribution at the first forward step for each block in semi-AR decoding. The model's preferred block size is implied at each forward step, which differs substantially from using a fixed size (black bold line). Interestingly, the PAD token confidence pattern in the first block closely aligns with that of the final block.}
    \label{fig:motivation_draft}
    \vspace{-0.1in}
\end{figure}

\subsection{Adaptive Block Drafting for Efficient Drafting in DLMs}\label{subsec:Adaptive Block Drafting}

Next, we propose \textbf{Adaptive Block Drafting} (ABD), an efficient drafting method that further reduces inference cost.
ABD is built on another observation we make in DLMs, which we term \textit{bidirectional inertia}. 
At any forward pass, the model's confidence decays away from known context — left-to-right for generated tokens, and right-to-left for PAD tokens (Figure~\ref{fig:motivation_draft}).
Exploiting this pattern, ABD adaptively determines truncation points (\textit{Tail Pruning}) first and block sizes (\textit{Flexible Block Sizing}) at each step, replacing the fixed input length and block size of standard semi-AR decoding. 

\paragraph{Tail pruning.}\label{tailprune}
Given the fully masked input $x_1$ (\textit{i.e.}, $x_1^i = \mathrm{M}$ for every token position $i \in \{1,\ldots,L\}$), we extract the prediction $\hat{x}_0$ from the model $p_\theta$: 
$\hat{x}_0^i = \arg\max_{v\in V} p_\theta(x_0^i=v \mid x_1)$. 
We define the corresponding confidence as $\mathrm{conf}^1_i:=p_\theta(x_0^i=\hat{x}_0^i \mid x_1)$. 
We then compute the cumulative average confidence over the suffix starting at position $L$:
$\overline{\mathrm{conf}}^{\text{tail}}_{\,i} = \frac{1}{L-i+1}\sum_{k = i}^{L} \mathrm{conf}^1_k$.
We determine the earliest position in the reverse order (starting from $L$) at which the cumulative average confidence becomes lower than the threshold $\alpha$: 
$i^\star=\max\{\, i \in \{1,\ldots,L\} \mid \overline{\mathrm{conf}}^{\text{tail}}_{\,i} < \alpha \,\}$.
Finally, we obtain the pruned input sequence $x_1^\star$ by truncating $x_1$: 
$x_1^\star = (x_1^1,\ldots,x_1^{\,i^\star-1})$. 
Intuitively, we drop the meaningless tail region where the model is likely to enumerate PAD tokens, and hence reduce the computational cost by shortening input sequence length below the preset length $L$.

\paragraph{Flexible block sizing.}\label{blocksizing}
Let $\mathcal{S}_{\text{block}}=\{s_1<\cdots<s_M\}$ denote the block-selection steps among the total $S$ forward steps.
At each $s_m\in\mathcal{S}_{\text{block}}$, given $x_{s_m}$, we compute 
$\hat{x}_0^i=\arg\max_{v\in V}p_\theta(x_0^i=v\mid x_{s_m})$ 
and 
$\mathrm{conf}^{s_m}_i:=p_\theta(x_0^i=\hat{x}_0^i\mid x_{s_m})$. 
Let $b_m$ be the right boundary of the $m$-th block, with $b_0\triangleq0$. 
For $i>b_{m-1}$, we compute 
$\overline{\mathrm{conf}}^{\text{block}}_{\,i}
=
\frac{1}{i-b_{m-1}}
\sum_{k=b_{m-1}+1}^{i}\mathrm{conf}^{s_m}_k$, 
and choose the first position where this average falls below $\beta$:
$j^\star=\min\{\,i\in\{b_{m-1}+1,\ldots,L\}\mid
\overline{\mathrm{conf}}^{\text{block}}_{\,i}<\beta\,\}$.
We set $b_m\triangleq j^\star$ and 
$\mathcal{B}_m=\{\,j\mid b_{m-1}+1\le j\le b_m\,\}$.
After $\mathcal{B}_m$ is filled, the next block is selected at $s_{m+1}$.
In contrast to a conventional use of fixed block size $\ell$, this lets the model dynamically allocate longer blocks where it is confident and shorter blocks where uncertainty remains, aligning the decoding granularity with the model's certainty (Figure~\ref{fig:motivation_draft}, right).

\paragraph{Block filling.}\label{blockfill}
Within each selected block $\mathcal{B}_m$, we adopt the unmasking rule of~\cite{klass} to unmask multiple confident positions in parallel. 
At each step $s$, we obtain the prediction 
$\hat{x}_0^i=\arg\max_{v\in V}p_\theta(x_0^i=v\mid x_s)$ 
and its confidence 
$\mathrm{conf}^{s}_i:=p_\theta(x_0^i=\hat{x}_0^i\mid x_s)$. 
We then select confident masked positions within the block:
$\mathcal{S}_s=\{\,i\in\mathcal{B}_m\mid x_s^i=\mathrm{M},\ \mathrm{conf}^{s}_i>\tau\,\}$.
If $\mathcal{S}_s$ is non-empty, all positions in $\mathcal{S}_s$ are unmasked simultaneously; otherwise, Top-$k$ masked positions in $\mathcal{B}_m$ are unmasked according to $\mathrm{conf}^{s}_i$. 
This process repeats until $\mathcal{B}_m$ is fully filled, after which the next block $\mathcal{B}_{m+1}$ is selected. 

In summary, ABD aligns the decoding schedule with the model's own predictive distribution rather than predetermined hyperparameters, yielding both efficiency and quality.
Table~\ref{tab:recon_ablation}a demonstrates that each component contributes substantially, and their combination outperforms semi-AR by a significant margin while using fewer forward passes.

\section{Experiments}\label{experiments}

\subsection{Setups}

\begin{table*}[t]
\centering
\scriptsize
\setlength{\tabcolsep}{2.5pt}
\renewcommand{\arraystretch}{1.05}

\caption{\textbf{Main results: post-hoc compatibility.} Comparison of performance and sampling steps on reasoning benchmarks across various training-free decoding methods. 15 voting candidates for ReCon. See Appendix~\ref{Appendix:steps} for a detailed description of the additional sampling steps.}
\label{tab:main}

\begin{tabular}{l|
  c @{\hspace{3pt}} D c
  c @{\hspace{3pt}} D c
  c @{\hspace{3pt}} D c
  c @{\hspace{3pt}} D c}
\toprule
\multirow{2}{*}{\textbf{Method}}
& \multicolumn{3}{c}{\textbf{GSM8K}}
& \multicolumn{3}{c}{\textbf{ARC-C}}
& \multicolumn{3}{c}{\textbf{TruthfulQA}}
& \multicolumn{3}{c}{\textbf{MATH}} \\
\cmidrule(lr){2-4}\cmidrule(lr){5-7}\cmidrule(lr){8-10}\cmidrule(lr){11-13}
& \acc & & \steps
& \acc & & \steps
& \acc & & \steps
& \acc & & \steps \\
\midrule

\multicolumn{13}{c}{\textbf{LLaDA}} \\
\midrule

semi-AR
& 75.21 & & 128.0
& 78.41 & & 128.0
& 51.61 & & 128.0
& 33.00 & & 128.0 \\

\text{semi-AR + Self-Refine}
& 77.63 & & 384.0
& \textbf{82.00} & & 384.0
& 51.32 & \accdrop{0.29} & 384.0
& 29.80 & \accdrop{3.20} & 384.0 \\

\rowcolor{gray!15}
\textbf{semi-AR + ReCon (Ours)}
& \textbf{78.32} & \textbf{\accdelta{3.11}} & 134.0
& 81.31 & \textbf{\accdelta{2.90}} & 134.0
& \textbf{54.24} & \textbf{\accdelta{2.63}} & 134.0
& \textbf{33.20} & \textbf{\accdelta{0.20}} & 134.0 \\
\midrule

confidence fallback
& 78.54 & & 69.7
& 75.51 & & 51.8
& 48.98 & & 52.4
& 31.60 & & 79.8 \\

\text{confidence fallback + Self-Refine}
& 79.61 & & 157.1
& 77.13 & & 190.2  
& 47.95 & \accdrop{1.03} & 190.8 
& 29.80 & \accdrop{1.80} & 184.1 \\

\rowcolor{gray!15}
\textbf{confidence fallback + ReCon (Ours)}
& \textbf{80.67} & \textbf{\accdelta{2.13}} & 75.7
& \textbf{80.12} & \textbf{\accdelta{4.61}} & 57.8
& \textbf{52.78} & \textbf{\accdelta{3.80}} & 58.4
& \textbf{33.60} & \textbf{\accdelta{2.00}} & 85.8 \\
\midrule

KLASS
& 79.38 & & 115.9
& 77.99 & & 95.8
& 49.12 & & 98.3
& 32.00 & & 137.5 \\

\text{KLASS + Self-Refine}
& 80.74 & & 258.3
& 79.78 & & 303.9
& 50.15 & & 324.1  
& 30.40 & \accdrop{1.60} & 300.3 \\

\rowcolor{gray!15}
\textbf{KLASS + ReCon (Ours)}
& \textbf{81.12} & \textbf{\accdelta{1.74}} & 121.9
& \textbf{82.94} & \textbf{\accdelta{4.95}} & 101.8
& \textbf{52.78} & \textbf{\accdelta{3.66}} & 104.3
& \textbf{33.00} & \textbf{\accdelta{1.00}} & 143.5 \\
\midrule

ABD (Ours)
& 75.36 & & 68.6
& 77.56 & & 44.1
& 47.81 & & 41.6
& 31.20 & & 82.6 \\

\text{ABD (Ours) + Self-Refine}
& 77.94 & & 168.1
& 77.05 & \accdrop{0.51} & 166.4  
& 51.17 & & 159.3
& 28.80 & \accdrop{2.40} & 186.8 \\

\rowcolor{gray!15}
\textbf{ABD (Ours) + ReCon (Ours)}
& \textbf{81.05} & \textbf{\accdelta{5.69}} & 74.6
& \textbf{81.06} & \textbf{\accdelta{3.50}} & 50.1
& \textbf{53.36} & \textbf{\accdelta{5.55}} & 47.6
& \textbf{35.60} & \textbf{\accdelta{4.40}} & 88.6 \\
\midrule

\multicolumn{13}{c}{\textbf{DREAM}} \\
\midrule

semi-AR
& 69.45 & & 128.0
& 81.31 & & 128.0
& 51.02 & & 128.0
& 29.00 & & 128.0 \\

\text{semi-AR + Self-Refine}
& \textbf{77.94} & & 384.0
& 80.20 & \accdrop{1.11} & 384.0   
& 52.34 & & 384.0
& 34.60 & & 384.0 \\

\rowcolor{gray!15}
\textbf{semi-AR + ReCon (Ours)}
& 76.12 & \textbf{\accdelta{6.67}} & 134.0
& \textbf{87.20} & \textbf{\accdelta{5.89}} & 134.0
& \textbf{58.19} & \textbf{\accdelta{7.17}} & 134.0
& \textbf{34.80} & \textbf{\accdelta{5.80}} & 134.0 \\
\midrule

confidence fallback
& 70.96 & & 70.4
& 79.61 & & 48.0
& 52.05 & & 42.1
& 32.00 & & 82.5 \\

\text{confidence fallback + Self-Refine}
& 77.03 & & 109.6
& 80.89 & & 91.0 
& 50.58 & \accdrop{1.47} & 90.1  
& 37.00 & & 122.6 \\

\rowcolor{gray!15}
\textbf{confidence fallback + ReCon (Ours)}
& \textbf{77.79} & \textbf{\accdelta{6.83}} & 76.4
& \textbf{86.35} & \textbf{\accdelta{6.74}} & 54.0
& \textbf{58.63} & \textbf{\accdelta{6.58}} & 48.1
& \textbf{38.20} & \textbf{\accdelta{6.20}} & 88.5 \\
\midrule

KLASS
& 76.80 & & 150.0
& 85.24 & & 83.8
& 55.26 & & 78.6
& 35.80 & & 153.3 \\

\text{KLASS + Self-Refine}
& \textbf{79.68} & & 224.6
& 85.15 & \accdrop{0.09} & 159.2  
& 56.14 & & 161.5  
& \textbf{38.00} & & 243.4 \\

\rowcolor{gray!15}
\textbf{KLASS + ReCon (Ours)}
& 77.03 & \textbf{\accdelta{0.23}} & 156.0
& \textbf{86.60} & \textbf{\accdelta{1.36}} & 89.8
& \textbf{58.04} & \textbf{\accdelta{2.78}} & 84.6
& 37.20 & \textbf{\accdelta{1.40}} & 159.3 \\
\midrule

ABD (Ours)
& 76.50 & & 76.6
& 84.22 & & 65.2
& 59.21 & & 61.6
& 32.80 & & 88.9 \\

\text{ABD (Ours) + Self-Refine}
& 77.26 & & 104.6
& 77.73 & \accdrop{6.49} & 90.4
& 52.63 & \accdrop{6.58} & 88.4  
& 34.40 & & 120.9 \\

\rowcolor{gray!15}
\textbf{ABD (Ours) + ReCon (Ours)}
& \textbf{78.39} & \textbf{\accdelta{1.89}} & 82.6
& \textbf{87.88} & \textbf{\accdelta{3.66}} & 71.2
& \textbf{59.50} & \textbf{\accdelta{0.29}} & 67.6
& \textbf{38.00} & \textbf{\accdelta{5.20}} & 94.9 \\
\bottomrule
\end{tabular}
\vspace{-0.1in}
\end{table*}

\paragraph{Models and baselines.} 
We adopt widely used instruction-tuned DLMs, \texttt{LLaDA 8B Instruct}~\cite{llada} and \texttt{Dream 7B Instruct}~\cite{dream}, and employ various training-free decoding methods as baselines, for fair comparison. 
We set the output length to 256. 
For all baseline methods using a fixed block size, we follow the common choice of 32 as the block size. 
For single-sample generation, we use settings similar to those of KLASS~\cite{klass}: the generation temperature is set to 0 for LLaDA and 0.2 for Dream, with nucleus (top-$p$) filtering at $p$ = 0.95 for Dream. 
Full configuration details for all experiments are provided in Appendix~\ref{appendix:hyperparameters}. 
All experiments were conducted using a single NVIDIA H100 GPU.

\paragraph{Datasets and metrics.} 
We evaluate on multiple widely used reasoning benchmarks.
GSM8K~\cite{gsm8k} is a benchmark dataset for evaluating language models’ mathematical reasoning and problem-solving abilities, while MATH~\cite{MATH} is a more challenging mathematical reasoning benchmark that includes competition-level problems. 
ARC-C~\cite{arcc} is the Challenge Set of AI2’s ARC dataset, which tests scientific knowledge that is difficult to solve via simple keyword matching or retrieval. 
TruthfulQA~\cite{truthfulqa} evaluates a language model’s tendency to generate false information. 
For evaluation on comprehensive open-ended generation tasks, refer to Appendix~\ref{app:openended}.

\subsection{Main Results}

As shown in Table~\ref{tab:main}, ReCon substantially improves the performance of outputs from various decoding baselines with only a minimal additional computational overhead (\textbf{only 6 batched steps}, \textit{i.e.}, 4.7\% of total steps for semi-AR).
ReCon demonstrates consistent and robust gains across a wide range of challenging reasoning tasks, including mathematical, scientific, and factual reasoning. 
In particular, it consistently improves a widely used semi-AR baseline~\cite{llada}, a general parallel generation method (confidence fallback)~\cite{klass}, and a state-of-the-art parallel generation method (KLASS)~\cite{klass}, with gains of up to 7.17\%, 6.83\%, and 4.95\%, respectively. 
Moreover, when combined with ABD, our full pipeline (ABD+ReCon) not only outperforms the state-of-the-art parallel decoding method KLASS~\cite{klass} on TruthfulQA~\cite{truthfulqa} by 4.24\%, but also reduces the number of forward steps by 51.64\%. 
Overall, these results indicate the strong post-hoc compatibility and broad applicability of ReCon across diverse decoding frameworks, while emphasizing the efficiency and practical advantages of ABD. 
Meanwhile, Self-Refine~\cite{selfrefine}, a prompt-based refinement method proposed as a post-hoc refinement approach for ARMs, performs poorly when applied to DLMs. 
In particular, despite imposing a substantial cost burden by requiring up to $3\times$ as many forward steps as the baseline, it fails to yield consistent performance gains and even degrades performance by up to 6.58\%. 
These results highlight that ReCon is a robust post-hoc refinement method tailored to DLMs.

\providecommand{\vcentermethod}[1]{\begin{tabular}[c]{@{}l@{}}#1\end{tabular}}
\providecommand{\vcenterone}[1]{\begin{tabular}[c]{@{}c@{}}#1\end{tabular}}
\providecommand{\twolineaccmetric}[2]{\begin{tabular}[c]{@{}c@{}}#1\\[-1pt]{\scriptsize #2}\end{tabular}}

\begin{table*}[t]
\centering
\scriptsize
\setlength{\tabcolsep}{1.3pt}
\renewcommand{\arraystretch}{1.12}

\caption{\textbf{Main results: comparison with lightweight methods.}
Comparison of accuracy (\%), sampling steps, latency (sec), and peak VRAM usage (GB) on reasoning benchmarks for lightweight and revocable decoding frameworks using \texttt{LLaDA 8B Instruct}. ReCon uses the lightweight 6 candidate configuration. Refer to Appendix~\ref{appendix:hyperparameters} for full configuration. We bold the best and underline the second-best results for each metric among lightweight and revocable decoding frameworks.}
\label{tab:main_vs_lightweight}

\begin{tabular}{l|
  c c c c
  c c c c
  c c c c
  c c c c}
\toprule
\multirow{2}{*}{\textbf{Method}}
& \multicolumn{4}{c}{\textbf{GSM8K}}
& \multicolumn{4}{c}{\textbf{ARC-C}}
& \multicolumn{4}{c}{\textbf{TruthfulQA}}
& \multicolumn{4}{c}{\textbf{MATH}} \\
\cmidrule(lr){2-5}\cmidrule(lr){6-9}\cmidrule(lr){10-13}\cmidrule(lr){14-17}
& \textbf{Acc}$\uparrow$ & \textbf{Steps}$\downarrow$ & \textbf{Lat}$\downarrow$ & \textbf{Vram}$\downarrow$
& \textbf{Acc}$\uparrow$ & \textbf{Steps}$\downarrow$ & \textbf{Lat}$\downarrow$ & \textbf{Vram}$\downarrow$
& \textbf{Acc}$\uparrow$ & \textbf{Steps}$\downarrow$ & \textbf{Lat}$\downarrow$ & \textbf{Vram}$\downarrow$
& \textbf{Acc}$\uparrow$ & \textbf{Steps}$\downarrow$ & \textbf{Lat}$\downarrow$ & \textbf{Vram}$\downarrow$ \\
\midrule

semi-AR
& 75.2 & 128.0 & 4.8 & 16.5
& 78.4 & 128.0 & 4.9 & 20.0
& 51.6 & 128.0 & 4.8 & 20.2
& 33.0 & 128.0 & 4.9 & 25.9 \\

\vcentermethod{KLASS}
& \vcenterone{\underline{79.4}} & \vcenterone{115.9} & \vcenterone{3.1} & \vcenterone{31.1}
& \twolineaccmetric{\underline{78.1}}{\accdrop{0.3}} & \vcenterone{95.8} & \vcenterone{2.6} & \vcenterone{36.6}
& \twolineaccmetric{\underline{49.1}}{\accdrop{2.5}} & \vcenterone{98.3} & \vcenterone{2.7} & \vcenterone{27.0}
& \twolineaccmetric{32.0}{\accdrop{1.0}} & \vcenterone{137.5} & \vcenterone{3.7} & \vcenterone{41.4} \\

\vcentermethod{WINO}
& \vcenterone{76.4} & \vcenterone{\textbf{55.3}} & \vcenterone{\textbf{2.0}} & \vcenterone{\underline{28.3}}
& \twolineaccmetric{58.0}{\accdrop{20.4}} & \vcenterone{\underline{59.1}} & \vcenterone{2.7} & \vcenterone{39.6}
& \twolineaccmetric{46.1}{\accdrop{5.5}} & \vcenterone{\textbf{41.3}} & \vcenterone{\textbf{1.5}} & \vcenterone{\underline{21.8}}
& \vcenterone{\underline{33.6}} & \vcenterone{\textbf{73.7}} & \vcenterone{\textbf{2.6}} & \vcenterone{34.6} \\

\vcentermethod{Saber}
& \twolineaccmetric{73.3}{\accdrop{1.9}} & \vcenterone{91.3} & \vcenterone{\underline{2.3}} & \vcenterone{\textbf{17.5}}
& \twolineaccmetric{63.4}{\accdrop{15.0}} & \vcenterone{92.9} & \vcenterone{\textbf{2.4}} & \vcenterone{\textbf{18.7}}
& \twolineaccmetric{41.2}{\accdrop{10.4}} & \vcenterone{92.0} & \vcenterone{2.4} & \vcenterone{\textbf{16.5}}
& \vcenterone{33.2} & \vcenterone{105.4} & \vcenterone{\underline{2.8}} & \vcenterone{\textbf{19.4}} \\

\midrule

\rowcolor{gray!15}
\vcentermethod{\textbf{ABD + ReCon}}
& \twolineaccmetric{\textbf{80.1}}{\textbf{\accdelta{4.9}}} & \vcenterone{\underline{74.6}} & \vcenterone{3.2} & \vcenterone{28.9}
& \twolineaccmetric{\textbf{81.5}}{\textbf{\accdelta{3.1}}} & \vcenterone{\textbf{50.1}} & \vcenterone{\underline{2.5}} & \vcenterone{\underline{26.8}}
& \twolineaccmetric{\textbf{52.1}}{\textbf{\accdelta{0.5}}} & \vcenterone{\underline{47.6}} & \vcenterone{\underline{2.3}} & \vcenterone{24.3}
& \twolineaccmetric{\textbf{35.2}}{\textbf{\accdelta{2.2}}} & \vcenterone{\underline{88.6}} & \vcenterone{3.8} & \vcenterone{\underline{31.4}} \\

\bottomrule
\end{tabular}
\vspace{-0.1in}
\end{table*}


\newcommand{\grayvcell}[1]{%
  \begingroup
  \setlength{\fboxsep}{2pt}%
  \colorbox{gray!15}{\vphantom{0}\,#1\,}%
  \endgroup
}

\providecommand{\vcentermethod}[1]{%
  \begin{tabular}[c]{@{}l@{}}#1\end{tabular}%
}

\providecommand{\vcenterone}[1]{%
  \begin{tabular}[c]{@{}c@{}}#1\end{tabular}%
}

\providecommand{\twolineaccmetric}[2]{%
  \begingroup
  \renewcommand{\arraystretch}{0.70}%
  \begin{tabular}[c]{@{}c@{}}%
    #1\\[0pt]%
    {\scriptsize #2}%
  \end{tabular}%
  \endgroup
}

\providecommand{\accdelta}[1]{%
  \textcolor{green!60!black}{(+#1)}%
}

\providecommand{\accdrop}[1]{%
  \textcolor{red!70!black}{(-#1)}%
}

\providecommand{\twolinemetric}[2]{%
  \begingroup
  \renewcommand{\arraystretch}{0.70}%
  \begin{tabular}[c]{@{}c@{}}%
    #1\\[0pt]%
    {\scriptsize #2}%
  \end{tabular}%
  \endgroup
}

\providecommand{\costratio}[1]{%
  \textcolor{blue!60!black}{($\times$#1)}%
}

\begin{wraptable}{r}{0.57\textwidth}
\vspace{0pt}
\centering
\scriptsize
\setlength{\tabcolsep}{1.0pt}
\renewcommand{\arraystretch}{1.0}

\caption{\textbf{Effect of candidate count.} Impact of the number of voting candidates $N$ on performance and computing cost.}
\label{tab:ReCon_scaling}

\resizebox{\linewidth}{!}{%
\begin{tabular}{l|
  c c c c
  c c c c}
\toprule
\multirow{2}{*}{\textbf{Method}}
& \multicolumn{4}{c}{\textbf{TruthfulQA}}
& \multicolumn{4}{c}{\textbf{MATH}} \\
\cmidrule(lr){2-5}\cmidrule(lr){6-9}
& \textbf{Acc}$\uparrow$ & \textbf{Lat}$\downarrow$ & \textbf{Steps}$\downarrow$ & \textbf{Vram}$\downarrow$
& \textbf{Acc}$\uparrow$ & \textbf{Lat}$\downarrow$ & \textbf{Steps}$\downarrow$ & \textbf{Vram}$\downarrow$ \\
\midrule

semi-AR
& 51.0 & 2.7 & 128.0 & 17.4
& 29.0 & 2.8 & 128.0 & 20.8 \\

\vcentermethod{+ Self-Refine}
& \twolineaccmetric{49.7}{\accdrop{1.3}}
& \vcenterone{9.3} & \vcenterone{384.0} & \vcenterone{19.2}
& \vcenterone{33.2}
& \vcenterone{10.5} & \vcenterone{384.0} & \vcenterone{23.7} \\

\midrule

\vcentermethod{Ours ($N=3$)}
& \twolineaccmetric{54.1}{\textbf{\accdelta{3.1}}}
& \vcenterone{1.6} & \vcenterone{68.4} & \vcenterone{18.6}
& \twolineaccmetric{32.6}{\textbf{\accdelta{3.6}}}
& \vcenterone{2.3} & \vcenterone{96.2} & \vcenterone{26.6} \\

\vcentermethod{Ours ($N=6$)}
& \twolineaccmetric{59.4}{\textbf{\accdelta{8.4}}}
& \vcenterone{1.8} & \vcenterone{68.4} & \vcenterone{24.8}
& \twolineaccmetric{33.8}{\textbf{\accdelta{4.8}}}
& \vcenterone{2.5} & \vcenterone{96.2} & \vcenterone{34.8} \\

\rowcolor{gray!15}
\vcentermethod{Ours ($N=9$)}
& \twolineaccmetric{\textbf{61.0}}{\textbf{\accdelta{10.0}}}
& \vcenterone{2.0}
& \vcenterone{68.4}
& \vcenterone{29.5}
& \twolineaccmetric{\textbf{37.2}}{\textbf{\accdelta{8.2}}}
& \vcenterone{2.8}
& \vcenterone{96.2}
& \vcenterone{43.5} \\
\bottomrule
\end{tabular}
}
\vspace{-10pt}
\end{wraptable}

\noindent\textbf{Scaling analysis.}
Table~\ref{tab:ReCon_scaling} examines how the proposed framework (Ours: ABD + ReCon) scales with the number of voting candidates $N$, and contrasts it with Self-Refine as a representative prompt-based post-hoc baseline on \texttt{Dream 7B Instruct}.
Our method scales gracefully: across $N \in \{3, 6, 9\}$, accuracy improves monotonically while latency remains below the baseline.
The only resource that scales meaningfully with $N$ is peak VRAM, which we treat as a controllable trade-off rather than a hard cost: $N=3$ nearly matches baseline VRAM while still improving accuracy more than +3.0\%, and larger $N$ can be selected when memory budget allows.
Self-Refine, in contrast, fails on DLMs; its sequential text-level refinement requires 3$\times$ forward steps and 3--4$\times$ latency of the baseline, yet yields marginal or negative accuracy changes, suggesting that prompt-based refinement for ARMs may have limitations when applied to DLMs.


Next, to further demonstrate the advantage of ABD + ReCon as decoding frameworks for DLMs, we additionally compare it with recent state-of-the-art lightweight and revocable decoding frameworks, WINO~\cite{wino} and Saber~\cite{saber}, both of which are based on a draft-and-verify mechanism during intermediate decoding steps.
As shown in Table~\ref{tab:main_vs_lightweight}, it substantially outperforms these methods, while incurring comparable computational cost, showing that its gains do not simply come from additional computation. 
Even with only 6 voting candidates, ReCon consistently outperforms WINO across all datasets, with gains of up to 23.5\% on ARC-C, while using less VRAM than WINO on ARC-C, and MATH. It also substantially improves over Saber, especially on ARC-C (+18.1\%) and TruthfulQA (+10.9\%), with far fewer decoding steps (\textit{e.g.}, -42.8 and -44.4 steps, respectively).

\subsection{Ablation Study}
\paragraph{Submodules of ABD and ReCon.} 
Here, we conduct experiments to ablate the submodules that constitute ABD and ReCon.
First, Table~\ref{tab:recon_ablation}a presents the effectiveness of the two key components of ABD. Flexible Block Sizing and Tail Pruning, when applied individually, significantly improve the performance of the confidence fallback~\cite{klass} baseline. 
Moreover, when both components are applied together, they yield substantial gains (+5.04\% on ARC-C and +9.79\% on TruthfulQA). 
This demonstrates that ABD can overcompensate for the performance trade-off made by the confidence fallback method to accelerate decoding, by introducing only a minimal number of additional optimization steps. 
Notably, ABD achieves substantially higher performance than the semi-AR baseline (+2.91\% on ARC-C and +8.19\% on TruthfulQA), while using about 2× fewer forward passes. 
Second, Table~\ref{tab:recon_ablation}b illustrates the impact of UPM in ReCon. 
With only a single additional forward pass on a fully unmasked sample, DLMs tend to assign extremely low confidence to suspicious generations (see Appendix~\ref{app:u2u qualitative}). 
UPM leverages this property by excluding such positions from the hint context, yielding up to a 2.80\% gain over random hint construction on MATH.

\begin{table*}[t]
\vspace{-0.2in}
\centering

\caption{\textbf{Ablation studies of ReCon.} 
(a) Effectiveness of ABD. F and T indicate whether \textit{Flexible Block Sizing} and \textit{Tail Pruning} are enabled. 
(b) Effectiveness of UPM renoising. UPM stabilizes ReCon’s renoising patterns using only a single forward pass. Refer to Appendices~\ref{app:abd_all}--\ref{app:recon_all} for further analysis.}
\label{tab:recon_ablation}

\begin{minipage}[t]{0.50\textwidth}
\vspace{0pt}
\centering
\scriptsize
\setlength{\tabcolsep}{2.1pt}
\renewcommand{\arraystretch}{0.98}

\textbf{(a) Effectiveness of ABD}\\[2pt]

\begin{adjustbox}{width=\linewidth}
\begin{tabular}{l cc|cc|cc}
\toprule
\multirow{2}{*}{Method}
& \multicolumn{2}{c|}{Cfg}
& \multicolumn{2}{c|}{ARC-C}
& \multicolumn{2}{c}{TruthfulQA} \\
\cmidrule(lr){2-3}
\cmidrule(lr){4-5}
\cmidrule(lr){6-7}
& F & T
& Acc $\uparrow$ & Steps $\downarrow$
& Acc $\uparrow$ & Steps $\downarrow$ \\
\midrule

semi-AR
& -- & --
& 81.31 & 128.0
& 51.02 & 128.0 \\

\midrule

confidence fallback
& -- & --
& 79.18 & 47.1
& 49.42 & 40.6 \\

ABD (F)
& $\checkmark$ & --
& 82.42 & 68.7
& 53.95 & 69.8 \\

ABD (T)
& -- & $\checkmark$
& 83.70 & 51.9
& 54.97 & 48.5 \\

\rowcolor{gray!15}
\textbf{ABD (F,T)}
& $\checkmark$ & $\checkmark$
& \textbf{84.22} & 65.2
& \textbf{59.21} & 61.6 \\

\bottomrule
\end{tabular}
\end{adjustbox}
\end{minipage}
\hspace{0.01\textwidth}
\begin{minipage}[t]{0.455\textwidth}
\vspace{0pt}
\centering
\scriptsize
\setlength{\tabcolsep}{1.8pt}
\renewcommand{\arraystretch}{0.98}

\textbf{(b) Effectiveness of UPM}\\[2pt]

\begin{adjustbox}{width=\linewidth}
\begin{tabular}{l|c|cccc}
\toprule
Method
& vote
& GSM8K
& ARC-C
& TruthfulQA
& MATH \\
\midrule

\multicolumn{6}{c}{\textbf{LLaDA}} \\
\midrule

ABD
& --
& 75.36
& 77.56
& 47.81
& 31.20 \\

ABD + Random Renoise
& $\checkmark$
& 80.36
& 80.38
& 52.78
& 34.20 \\

\rowcolor{gray!15}
ABD + UPM Renoise
& $\checkmark$
& \textbf{81.05}
& \textbf{81.06}
& \textbf{53.36}
& \textbf{35.60} \\

\midrule
\multicolumn{6}{c}{\textbf{DREAM}} \\
\midrule

ABD
& --
& 76.50
& 84.22
& 59.21
& 32.80 \\

ABD + Random Renoise
& $\checkmark$
& \textbf{78.39}
& \textbf{88.05}
& 58.92
& 35.20 \\

\rowcolor{gray!15}
ABD + UPM Renoise
& $\checkmark$
& \textbf{78.39}
& 87.88
& \textbf{59.50}
& \textbf{38.00} \\

\bottomrule
\end{tabular}
\end{adjustbox}
\end{minipage}

\end{table*}

\paragraph{Robustness of anchor context initialization in ReCon.} 
Next, we conduct experiments to validate ReCon by contrasting it with alternative approaches. 
Table~\ref{tab:analysis_hint_majority}a shows that \emph{1-step $\rightarrow$ top 10\% hint}, which anchors the most confident tokens from a single forward pass on fully masked tokens, produces hints clustered around the left or right context rather than being uniformly scattered, and thus causes generation collapse under severe train--inference distribution mismatch (Section~\ref{sec:4.1}).
Meanwhile, randomly anchoring tokens from a single forward pass (\emph{1-step $\rightarrow$ rand. 10\% hint}) yields scattered anchors, but they remain semantically unreliable because they are derived from zero-context one-step predictions; intuitive qualitative examples are provided in Appendix~\ref{app:hint_comparison}.
These results show that effective anchors must be both scattered and semantically reliable, while \emph{ABD $\rightarrow$ top 10\% hint} further shows that anchor diversity is also important, since fixed highest-confidence anchors cannot diversify the candidates, reducing consistency voting to a meaningless procedure. 
Unlike these failure cases, ReCon's post-hoc anchor initialization avoids all of these collapse modes while achieving high accuracy (\emph{ABD $\rightarrow$ ReCon}), by satisfying all of these conditions for robust self-correction.

Table~\ref{tab:analysis_hint_majority}b further explains how ReCon achieves reliable gains under majority voting.
The high (\emph{Correct among $N$}) rate represents the dataset-level average fraction of ReCon-generated candidates that produce the correct prediction for each question.
Its consistently high value indicates that most candidate sets are already biased toward the correct answer, making majority voting robust.
This is further supported by the voting outcomes: the (\emph{Wrong $\rightarrow$ Correct}) rate, which measures successful self-correction from the wrong draft, is substantially higher than the (\emph{Correct $\rightarrow$ Wrong}) rate (\textit{i.e.}, decreasing the quality compared to draft), which captures cases where voting overturns an initially correct draft.
Consequently, the resulting accuracy gain reaches up to 8.87\% on ARC-C, highlighting ReCon's ability to correct erroneous drafts robustly.

\begin{table*}[t]
\centering

\caption{\textbf{Effectiveness of ReCon’s batch anchor initialization strategy.} (a) ReCon enables voting over high-quality samples by injecting diverse post-hoc uniform renoising patterns into a draft. For other methods, the top 10\% is selected based on confidence scores. (b) majority voting consistently improves accuracy over the draft output, while cases where a correct draft becomes wrong are rare. Evaluated on \texttt{LLaDA 8B Instruct}.}

\label{tab:analysis_hint_majority}

\begin{minipage}[t]{0.525\textwidth}
\vspace{0pt}
\centering
\footnotesize
\setlength{\tabcolsep}{4.2pt}
\renewcommand{\arraystretch}{1.46}

\textbf{(a) Effectiveness of anchor initialization strategy}\\[2pt]

\begin{adjustbox}{width=\linewidth}
\begin{tabular}{>{\raggedright\arraybackslash}p{0.4215\linewidth}|c|cccc}
\toprule
Method & vote & GSM8K & ARC-C & TruthfulQA & MATH \\
\midrule

1-step $\rightarrow$ top 10\% hint 
& -- & 16.91 & 3.84 & 1.46 & 12.20 \\

1-step $\rightarrow$ rand. 10\% hint 
& $\checkmark$ & 46.47 & 66.72 & 41.81 & 22.60 \\

ABD $\rightarrow$ top 10\% hint 
& -- & 58.00 & 76.11 & 48.54 & 23.60 \\
\rowcolor{gray!15}
\textbf{ABD $\rightarrow$ ReCon} 
& $\checkmark$ & \textbf{80.74} & \textbf{80.63} & \textbf{51.61} & \textbf{35.80} \\

\bottomrule
\end{tabular}
\end{adjustbox}
\end{minipage}
\hspace{0.015\textwidth}
\begin{minipage}[t]{0.432\textwidth}
\vspace{0pt}
\centering

\footnotesize
\textbf{(b) Analysis of voting candidates robustness}\\[2pt]

\scriptsize
\setlength{\tabcolsep}{3.2pt}
\renewcommand{\arraystretch}{1.0}
\setlength{\heavyrulewidth}{0.1175em}

\begin{adjustbox}{width=\linewidth}
\begin{tabular}{>{\raggedright\arraybackslash}p{0.34\linewidth}|cccc}
\toprule
Metric & GSM8K & ARC-C & TruthfulQA & MATH \\
\midrule

Correct among $N$
& 86.56 & 80.51 & 74.42 & 80.34 \\

\midrule

Correct $\rightarrow$ Wrong 
& 0.38 & 1.54 & 2.78 & 1.00 \\

Wrong $\rightarrow$ Correct 
& 3.18 & 10.41 & 8.78 & 5.00 \\

\midrule

Draft Accuracy
& 77.94 & 71.76 & 45.61 & 31.80 \\
\rowcolor{gray!15}
\textbf{Vote Accuracy} 
& \textbf{80.74} 
& \textbf{80.63} 
& \textbf{51.61} 
& \textbf{35.80} \\

\bottomrule
\end{tabular}
\end{adjustbox}
\end{minipage}
\vspace{-0.1in}
\end{table*}

\paragraph{Further analysis of anchor context.} Given a draft candidate, ReCon randomly re-noises and reconstructs most of the draft (\textit{e.g.}, 90\%). 
A natural question arises: Which type of tokens in the anchor context particularly lead to correct or wrong reconstruction? 
To answer this question, we analyze the relationship between reconstruction success and token types in anchor contexts. 
Interestingly, \textit{induced tokens} (intermediate computation results essential to the final answer) are particularly associated with reconstruction success or failure, whereas the other token types are not. 
Specifically, we categorize retained anchor tokens by type (Appendix~\ref{app:categories}). 
For each type, we compute the average number of anchor tokens in correct and wrong ReCon reconstruction candidates before voting, and then subtract the latter average from the former, separately for initially wrong and correct drafts. 
Positive values indicate an association with correct reconstruction, while negative values indicate an association with wrong reconstruction.

\begin{figure*}[t]
  \centering
  \vspace{-0.2in}
  \includegraphics[width=1.0\textwidth]{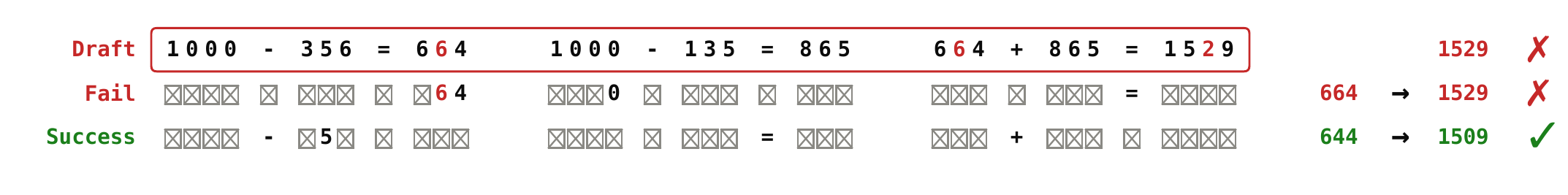}
  \caption{\textbf{An illustrative ReCon example from GSM8K test datapoint \#620.} Errors in the draft primarily arise from \textit{induced tokens}. Eventual hallucination is introduced by these intermediate mistakes (\textit{e.g.}, 664). If these errors remain in the 10\% anchor context, the reconstruction becomes conditioned on them and reproduces the hallucinations. In contrast, when these errors are probabilistically masked by 90\% heavy random masking, the erroneous information is no longer available to be conditioned, creating an opportunity for correction.}
  \label{fig:case620}
  \vspace{-0.1in}
\end{figure*}

\begin{wraptable}{r}{0.375\columnwidth}
\vspace{-0.175in}
\centering
\caption{\textbf{Average anchor token counts gap.}
Difference in retained anchor token counts,
averaged per prompt.}
\label{tab:token_type}
\scriptsize
\setlength{\tabcolsep}{1.5pt}
\renewcommand{\arraystretch}{1.1}
\begin{tabular*}{\linewidth}{@{\extracolsep{\fill}}lrr@{}}
\toprule
Token type
    & \makecell{Initially\\Wrong}
    & \makecell{Initially\\Correct} \\
\midrule
\textbf{Induced}
    & $\mathbf{-0.342}$ & $\mathbf{+0.491}$ \\
Formatting
    & $+0.169$ & $+0.189$ \\
Reasoning-structure
    & $-0.007$ & $-0.210$ \\
Input numerical
    & $+0.110$ & $-0.065$ \\
Local lexical
    & $+0.018$ & $+0.121$ \\
\bottomrule
\end{tabular*}
\vspace{-8pt}
\end{wraptable}

We collect the outputs of ReCon on GSM8K with \texttt{LLaDA} and \texttt{Dream}, and select those in which the prediction flipped after voting, \textit{i.e.}, cases where the anchor affected the flip. 
We then use \texttt{Gemini 3.5 Flash}~\citep{gemini_3_5_flash} to classify every token in the drafts from this population into five token types (Appendix~\ref{app:categories}). 
As shown in Table~\ref{tab:token_type}, retaining more \textit{induced tokens} as anchors can help maintain a correct draft, while it can also maintain a wrong one. 
Conversely, removing \textit{induced tokens} may compromise a correct draft, but it gives direct opportunities to revise the incorrect draft. 
Here, removing most of the \textit{induced tokens} by ReCon's aggressive 90\% remasking yields asymmetric gains. 
Since wrong reconstruction can vary widely, corruption of correct drafts tends to scatter votes across different answers.
In contrast, successful reconstruction from wrong drafts converge toward a single correct answer, concentrating votes on that answer. 
This asymmetry allows majority voting to mitigate the losses from draft corruption while leveraging gains from correction (Table~\ref{tab:analysis_hint_majority}b). 
In other words, ReCon can be interpreted as a simple and efficient statistical filter to detect \textit{induced tokens} and correct them: for initially incorrect drafts, heavy random remasking probabilistically masks most of these tokens and enables their correction.

Figure~\ref{fig:case620} illustrates the self-correction of ReCon on mathematical reasoning. 
GSM8K test datapoint \#620 requires the model to perform step-by-step reasoning: separately computing 1000 $-$ 356 and 1000 $-$ 135, and then aggregating the intermediate results. 
However, as illustrated in the draft, if the model mistakenly computes 1000 $-$ 356 as 664, this error propagates through subsequent reasoning steps, ultimately leading to an incorrect final answer, 1529. 
Successful self-correction therefore requires the model to revisit and correct the erroneous \textit{induced tokens}, 664.
If this value remains fixed in the anchor context, the model fails by attempting correction conditioned on the error. 
Thus, the key to self-correction is to remask potentially erroneous \textit{induced tokens} so that they no longer serve as conditioning context during reconstruction. In practice, identifying and remasking such tokens across diverse domains remains challenging. ReCon offers a simple solution to this challenge: applying heavy random remasking to the draft in a post-hoc manner, thereby constructing a pool of samples in which successful reconstructions form a majority. As demonstrated by comprehensive experiments, ReCon exhibits broad compatibility and effectiveness across a wide range of reasoning tasks.
\section{Conclusion}

We propose Renoise Consistency (ReCon) and Adaptive Block Drafting (ABD), training-free and post-hoc decoding methods for Diffusion Large Language Models (DLMs). 
We reveal the conditions for successful full-space diffusion, which can be achieved by resolving the train-inference mismatch in DLMs during the self-correction stage. 
We also uncover bidirectional inertia in DLMs, a phenomenon that can be leveraged for efficient and robust drafting. 
Based on these findings, ReCon reduces both the cost of achieving sample diversity and the cost of reconstruction, thereby unlocking efficient self-correction for DLMs. 
In parallel, ABD aligns drafting with model-preferred lengths and chunking to improve efficiency and performance. 
When combined, our methods significantly reduce latency and forward steps while robustly improving reasoning performance across comprehensive model architectures and datasets.
Finally, we discuss the potential limitations of our work in Appendix~\ref{limitations}.

\section*{Acknowledgements}
This research was supported in part by Institute for Information \& communications Technology Planning \& Evaluation (IITP) grant funded by the Korea government (MSIT) (No. RS-2020-II201361, Artificial Intelligence Graduate School Program (Yonsei University); No. RS-2026-25522672, Development of Unified Reasoning Technology Mimicking Human Cognition for Hierarchical Understanding and Unbounded Problem Solving; No. RS-2022-00143911, AI Excellence Global Innovative Leader Education Program)

\bibliographystyle{plainnat}
\bibliography{references}

\clearpage
\appendix
\setcounter{tocdepth}{2}
\startcontents[appendix]

{
\hypersetup{linkcolor=black}
\printcontents[appendix]{}{1}{\section*{\huge Appendix}}
}

\section{Algorithms}\label{appendix:algos}


\begin{minipage}{\textwidth}
\begin{algorithm}[H]
\caption{Adaptive Block Drafting}
\label{alg:ffd_revised}
\begin{algorithmic}[1]
\REQUIRE Model $p_\theta$, masked prompt\footnotemark, $x_1$, forward steps $T$
\ENSURE Draft $\hat{X}$

\STATE $x_1 \leftarrow \textsc{TailPrune}(x_1$)
\hfill {\scriptsize$\triangleright$ Sec.~\eqref{tailprune}

\STATE $m \leftarrow 0$, current block $\mathcal{B}_m \leftarrow \texttt{None}$
\FOR{$t = 1$ to $T$}
    \STATE $(\hat{x}_0,\;\mathrm{conf}) \sim p_{\theta}(x_{0}\mid x_t)$

    \IF{$\mathcal{B}_m$ is \texttt{None}}
        \STATE $m \leftarrow m + 1$
        \STATE $\mathcal{B}_m \leftarrow \textsc{BlockSize}(\hat{x}_0,\;\mathrm{conf})$
        \hfill {\scriptsize$\triangleright$ Sec.~\eqref{blocksizing}
    \ENDIF

    \STATE $x_{t+1} \leftarrow \textsc{BlockFill}(\hat{x}_0,\;\mathrm{conf}, \mathcal{B}_m)$
    \hfill {\scriptsize$\triangleright$ Sec.~\eqref{blockfill}

    \IF{\textsc{BlockFilled}$(B_m)$}
        \STATE $\mathcal{B}_m \leftarrow \texttt{None}$
    \ENDIF
\ENDFOR

\STATE $\hat{X} \leftarrow \textsc{Decode}(x_{T+1})$
\STATE \textbf{return} $\hat{X}$

}}}\end{algorithmic}
\end{algorithm}

{\footnotesize \textbf{Algorithm 1:} \textbf{Adaptive Block Drafting.} \textsc{TailPrune} and \textsc{BlockSize} refer to tail pruning and flexible block sizing in Section~\ref{subsec:Adaptive Block Drafting}, while \textsc{BlockFill} corresponds to block filling in the same section. \textsc{BlockFilled} indicates the transition to the next block selection step.}

\end{minipage}

\vspace{8pt}

\begin{minipage}{\textwidth}
\begin{algorithm}[H]
\caption{Renoise Consistency}
\label{alg:u2u_fewstep_vote}
\begin{algorithmic}[1]
\REQUIRE Model $p_\theta$, draft $\hat{X}$, batch $B$, forward steps $F$
\ENSURE Final prediction $y^\star$

\STATE $\hat{X}\leftarrow \textsc{UPM}(\hat{X})$
\hfill {\scriptsize$\triangleright$ Eq.~\eqref{eq:u2u}}

\STATE $X \leftarrow \textsc{BroadcastCopy}(\hat{X}, B)$
\hfill {\scriptsize$\triangleright$ $X\in\mathcal{V}^{B\times |\hat{X}|}$}
\STATE $X \leftarrow \textsc{Renoise}(X,\;0.9)$
\hfill {\scriptsize$\triangleright$ renoise 90\%, including UPM Masks}

\STATE $k \leftarrow \lfloor 0.9|\hat{X}| / F \rfloor$
\FOR{$t = 1$ to $F$}
    \STATE $(\hat{X}_0,\;\mathrm{conf}) \sim p_\theta(X_0 \mid X)$
    \hfill {\scriptsize$\triangleright$ batch forward}
    \vspace{1.5pt}
    \STATE $X \leftarrow \textsc{Unmask}(\hat{X}_0,\;\mathrm{conf},\;k)$
    \hfill {\scriptsize$\triangleright$ unmask top-$k$ confidence positions}
\ENDFOR

\STATE Parse $\{X^{(b,:)}\}_{b=1}^{B}$ into $\{(y_b,s_b)\}_{b=1}^{B}$
\hfill {\scriptsize$\triangleright\ \{(\text{pred}_b/\text{conf}_b)\}_{b=1}^{B}$}

\STATE $y^\star \leftarrow \textsc{MajorityVote}( \{y_b\}_{b=1}^B;\; \text{tie}\Rightarrow \arg\max s_b )$
\STATE \textbf{return} $y^\star$

\end{algorithmic}
\end{algorithm}

{\footnotesize \textbf{Algorithm 2:} \textbf{Renoise Consistency.} In Section~\ref{sec:4.2}, \textsc{UPM} corresponds to Step~1, \textsc{BroadcastCopy} and \textsc{Renoise} correspond to Step~2, and \textsc{Unmask} and \textsc{MajorityVote} correspond to Step~3.
}

\end{minipage}

\footnotetext{For simplicity, we denote the fully masked prompt by $X_1$ which omits the query tokens from the actual input sequence ($\big[\text{query};\,\texttt{[MASK]}^{|L|}\big]$).}

\clearpage
\section{Hyperparameter Settings}\label{appendix:hyperparameters}

The proposed Adaptive Block Drafting (ABD) and Renoise Consistency (ReCon) can be further optimized through hyperparameter tuning. We transparently report the representative settings used in our main experiments in Table~\ref{tab:hyperparams}, and also provide the hyperparameter search results for ABD in Table~\ref{tab:math-ablation}. Additional engineering ablation studies are discussed in Section~\ref{sec:ablations}. Following the general parallel decoding approach, confidence fallback~\cite{klass}, ABD applies top-$k$ = 2 in fallback scenarios. 

\begin{table}[h]
\centering
\caption{\textbf{Hyperparameter settings.} Default settings for different decoding methods.}
\label{tab:hyperparams}
\vspace{3mm}
\small
\setlength{\tabcolsep}{5pt}
\begin{tabular}{l | l | l}
\toprule
\textbf{Method} & \textbf{LLaDA} & \textbf{DREAM} \\
\midrule

semi-AR &
\multicolumn{2}{l}{block size = 32, top-$k$ = 2} \\
\midrule

conf. fallback &
\multicolumn{2}{l}{block size = 32, $\tau$ = 0.9, fallback top-$k$ = 2} \\
\midrule

KLASS &
$\tau$ = 0.6, kl = 0.015 &
$\tau$ = 0.9, kl = 0.001 \\
\midrule

WINO &
\multicolumn{2}{l}{drafting threshold = 0.7, verification threshold = 0.9} \\
\midrule

Saber &
\multicolumn{2}{l}{$n$ = 2, $\mu$ = 8} \\
\midrule

\rowcolor{gray!15}
ABD &
$\tau$ = 0.9, $\alpha$ = 0.7, $\beta$ = 0.6 &
$\tau$ = 0.9, $\alpha$ = 0.9, $\beta$ = 0.5 \\
\midrule

\rowcolor{gray!15}
ReCon &
\multicolumn{2}{l}{$N$ = 15, steps = 5, UPM bottom-$u$ = 3} \\
\bottomrule
\end{tabular}
\end{table}

{
\begin{table}[h]
\centering
\small
\setlength{\tabcolsep}{3pt}
\caption{\textbf{Ablation study on $\beta$ and $\alpha$.} $\beta$ (flexible block sizing) and $\alpha$ (tail pruning) for MATH accuracy (\%).}
\label{tab:math-ablation}

\vspace{3mm}
\begin{minipage}{0.35\linewidth}
\centering
\resizebox{1\linewidth}{!}{%
\begin{tabular}{cc|c||cc|c}
\toprule
\multicolumn{3}{c||}{\textbf{LLaDA}} & \multicolumn{3}{c}{\textbf{DREAM}} \\
$\beta$ & $\alpha$ & Acc & $\beta$ & $\alpha$ & Acc \\
\midrule
0.9 & 0.7 & 32.6 & 0.9 & 0.9 & \textbf{38.6} \\
0.8 & 0.7 & 30.0 & 0.8 & 0.9 & 37.6 \\
0.7 & 0.7 & \underline{34.4} & 0.7 & 0.9 & 32.6 \\
0.6 & 0.7 & \textbf{35.6} & 0.6 & 0.9 & 37.2 \\
0.5 & 0.7 & 32.2 & 0.5 & 0.9 & \underline{38.0} \\
\bottomrule
\end{tabular}}
\end{minipage}\hspace{4mm}\begin{minipage}{0.35\linewidth}
\centering
\resizebox{1\linewidth}{!}{%
\begin{tabular}{cc|c||cc|c}
\toprule
\multicolumn{3}{c||}{\textbf{LLaDA}} & \multicolumn{3}{c}{\textbf{DREAM}} \\
$\beta$ & $\alpha$ & Acc & $\beta$ & $\alpha$ & Acc \\
\midrule
0.6 & 0.9 & \underline{33.8} & 0.5 & 0.9 & \underline{38.0} \\
0.6 & 0.8 & 32.6 & 0.5 & 0.8 & \textbf{38.8} \\
0.6 & 0.7 & \textbf{35.6} & 0.5 & 0.7 & 37.8 \\
0.6 & 0.6 & 29.6 & 0.5 & 0.6 & 35.8 \\
0.6 & 0.5 & 29.6 & 0.5 & 0.5 & 32.6 \\
\bottomrule
\end{tabular}}
\end{minipage}
\end{table}
}

\section{Additional Ablation Study on Adaptive Block Drafting}\label{app:abd_all}



\subsection{Additional Analysis of Tail Pruning}\label{app:tailprune}

\begin{figure}[h]
    \centering
    \includegraphics[width=\columnwidth]{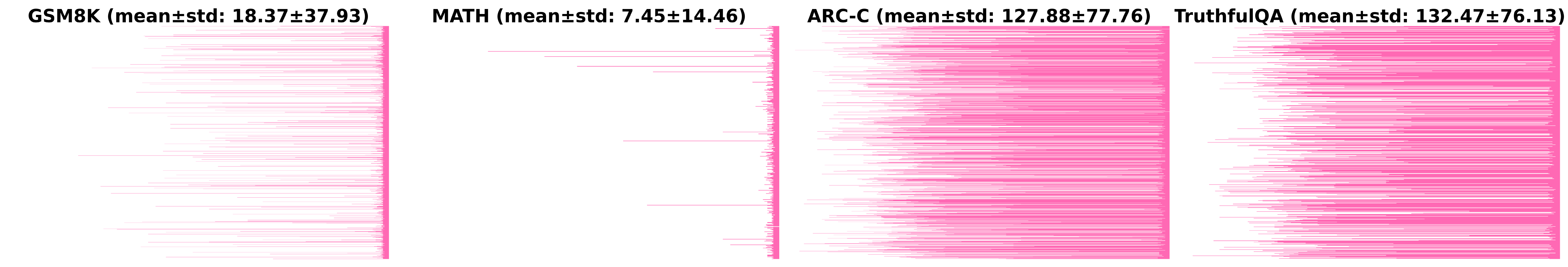}

    \vspace{0.3cm} 

    \includegraphics[width=\columnwidth]{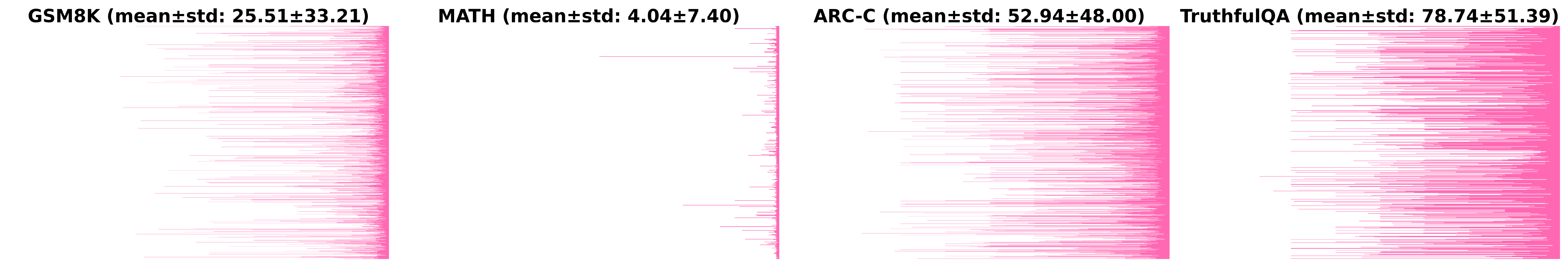}

    \caption{\textbf{Pruned tail length (pink) visualization.} Top: \texttt{LLaDA 8B Instruct}.   Bottom: \texttt{Dream 7B Instruct}.
}
    \label{fig:truncation_before}
\end{figure}
Tail Pruning is designed to reduce FLOPs wasted on generating unnecessary PAD tokens by predicting the output length desired by the model. 
As shown in Figure~\ref{fig:truncation_before}, for the mathematically intensive reasoning dataset \textsc{MATH}, the model desires the longest reasoning trajectory, and thus pruning is minimal. 
In contrast, for multi-choice tasks such as ARC-C and TruthfulQA, where the input questions contain many clues that allow reasoning to be shortened, the model’s desired output length is relatively shorter, leading to a larger amount of pruning.
We verify through the re-paraphrase experiment in Table~\ref{tab:tail_window_paraphrase} that this difference is \textbf{not} caused by the model memorizing the dataset formats.
In other words, the observed variation in tail length arises from a characteristic where the model implicitly encodes the desired output length during the first forward pass.


\begin{table}[h]
\centering
\caption{\textbf{Effect of stylistic paraphrasing on tail length.} The tail length is not determined solely by the stylistic patterns of the input prompt that the model has memorized.
Even when we use \texttt{GPT-4o-mini} to re-paraphrase the questions in GSM8K and ARC-C while preserving their semantic content but substantially altering the question style, we observe similar tail lengths.
This suggests that the model implicitly encodes the final output length from the very first forward pass conditioned on the input prompt, as we argued in Section~\ref{subsec:Adaptive Block Drafting}.}
\label{tab:tail_window_paraphrase}

\vspace{0.05in}
\small
\setlength{\tabcolsep}{5.8pt}
\renewcommand{\arraystretch}{1.22}
\setlength{\arrayrulewidth}{0.45pt}

\begin{tabular}{l|l|c|c|c||c|c|c}
\noalign{\hrule height 0.9pt}
\multirow{2}{*}{Prompt} 
& \multirow{2}{*}{Method} 
& \multicolumn{3}{c||}{GSM8K} 
& \multicolumn{3}{c}{ARC-C} \\
\cline{3-8}
& 
& Acc. $\uparrow$ 
& Length 
& ROUGE-1 
& Acc. $\uparrow$ 
& Length 
& ROUGE-1 \\
\hline

\multirow{2}{*}{Original}
& semiAR 
& 69.45\% 
& 256.00 
& \multirow{4}{*}{\makecell[c]{\scriptsize F1 $0.75{\pm}0.11$\\\scriptsize P $0.75$ / R $0.75$}}
& 81.31\% 
& 256.00 
& \multirow{4}{*}{\makecell[c]{\scriptsize F1 $0.74{\pm}0.07$\\\scriptsize P $0.70$ / R $0.80$}} \\
\cline{2-4}\cline{6-7}

& Ours 
& \textbf{78.39\%} 
& \textbf{230.49} 
& 
& \textbf{87.20\%} 
& \textbf{203.06} 
& \\
\cline{1-4}\cline{6-7}

\multirow{2}{*}{Paraphrased}
& semiAR 
& 72.23\% 
& 256.00 
& 
& 83.41\% 
& 256.00 
& \\
\cline{2-4}\cline{6-7}

& Ours 
& \textbf{78.28\%} 
& \textbf{233.19} 
& 
& \textbf{88.64\%} 
& \textbf{214.00} 
& \\

\noalign{\hrule height 0.9pt}
\end{tabular}

\end{table}

The ROUGE-1 scores reported in Table~\ref{tab:tail_window_paraphrase} confirm that re-paraphrasing introduces sufficient variation in question styles.
We enforced the system prompt to preserve the content of the questions while allowing stylistic changes, and additionally applied a verification procedure using \texttt{GPT-4o-mini}~\cite{gpt4techreport}, to filter out potentially hallucinated instances. 
After verification, 48 out of 1,319 instances in GSM8K and 63 out of 1,172 instances in ARC-C were identified as hallucinated and excluded from evaluation.

The results demonstrate that the length of the pruned tails in the re-paraphrased dataset is similar to that in the original dataset.
For example, the average generation lengths after pruning in GSM8K are 233.19 and 230.49, respectively, indicating strong consistency. 
This highlights the stability and robustness of our first-step tail pruning, suggesting that the observed behavior is not a pattern overfitted to a specific dataset format during training, but rather reflects DLMs’ implicit ability to predict output length at the first step. 
We explicitly extract this capability in Adaptive Block Drafting, thereby reducing token waste.

\section{Additional Ablation Study on Renoise Consistency}\label{app:recon_all}
\subsection{Clarification on Additional Steps Computation}\label{Appendix:steps}
Across all experiments in Table~\ref{tab:main}, we additionally generate all samples using only \textbf{6 forward steps}. 
Given a prepared output $\hat{X}$, prompt length $P$, output length $L$, and the number of self-correction candidates being $N$, the 6 steps are computed as follows:
\begin{itemize}
    \item \textbf{1 step} consists of a single Uncertainty-aware pre-masking (UPM) forward pass over the sequence of shape $[1, P+L]$.
    \item The remaining \textbf{5 steps} are applied in parallel over a broadcasted batch of shape $[N, P+L]$, where $\hat{X}$ is replicated $N$ times.
\end{itemize}

\paragraph{Renoise-consistency.}
ReCon is an efficient post-hoc self-correction method applied to an already generated output $\hat{X}$. 
It rapidly produces $N$ diverse candidates and selects the best one. 
To maximize self-consistency, we perform \textit{majority voting} and choose the most frequently occurring value. 
In the event of a tie (\textit{i.e.}, two or more values appearing with the same highest frequency), we select the final output as the sample with the highest mean confidence.

\paragraph{Noise injection and fixed-step unmasking.}
To generate diversity, we inject 90\% randomized re-mask noise patterns into the batch of shape $[N, P:P+L]$, while also including fixed UPM masks. 
This allows us to allocate the top-$k$ unmasking budget across the 90\% masked tokens over five steps, enabling the use of a fixed number of steps.

For example, when the output length of $\hat{X}$ is $256$, $90\%$ corresponds to $230$ tokens. To unmask all $230$ tokens within 5 steps, we compute:
\[
230 \mathbin{//} 5 = 46.
\]
Thus, at each step, we unmask the \textbf{top-46 confidence tokens in parallel}.

Prior work~\cite{fastandfluent} reports that such massive simultaneous unmasking (\textit{e.g.}, 46 tokens at once) can cause collapse; however, in Section~\ref{sec:ReCon}, we present a method that fundamentally resolves this issue.

When using conventional sampling methods~\cite{gumbel, llada, klass, dream}, generating $N$ sequences of similar quality requires $N \times 128$ decoding steps for an input of length $L$, based on semi-autoregressive decoding with top-2 confidence unmasking. 
In contrast, our method requires only $1 \times 1$ step for UPM and an additional $N \times 5$ steps. 
Therefore, comparing $128N$ with $5N + 1$, our approach achieves approximately $\times25$ reduction in computing cost for generating $N$ candidates.

Furthermore, conventional sampling methods for DLMs have clear limitations not only in terms of cost, but also from the perspective of robustly generating diverse candidates. For this discussion, please refer to Appendix~\ref{app:sampling_collpase}.

\subsection{Analysis of Hint Context Initialization}\label{app:hint_comparison}

In the ReCon framework, we demonstrate that constructing a scattered hint context enables the recovery of the original output quality within only a few steps. 
One might question whether it is possible to entirely eliminate the process of constructing such hints from samples generated by other multi-step decoding methods. 
However, as quantitatively shown in Table~\ref{tab:recon}, the hint context derived from the early steps of naive parallel generation fails to achieve either sufficient diversity or high generation quality. 
In this section, we provide intuitive insights into the source of this discrepancy through concrete qualitative examples.

\begin{figure}[h]
    \centering
    \includegraphics[width=\columnwidth]{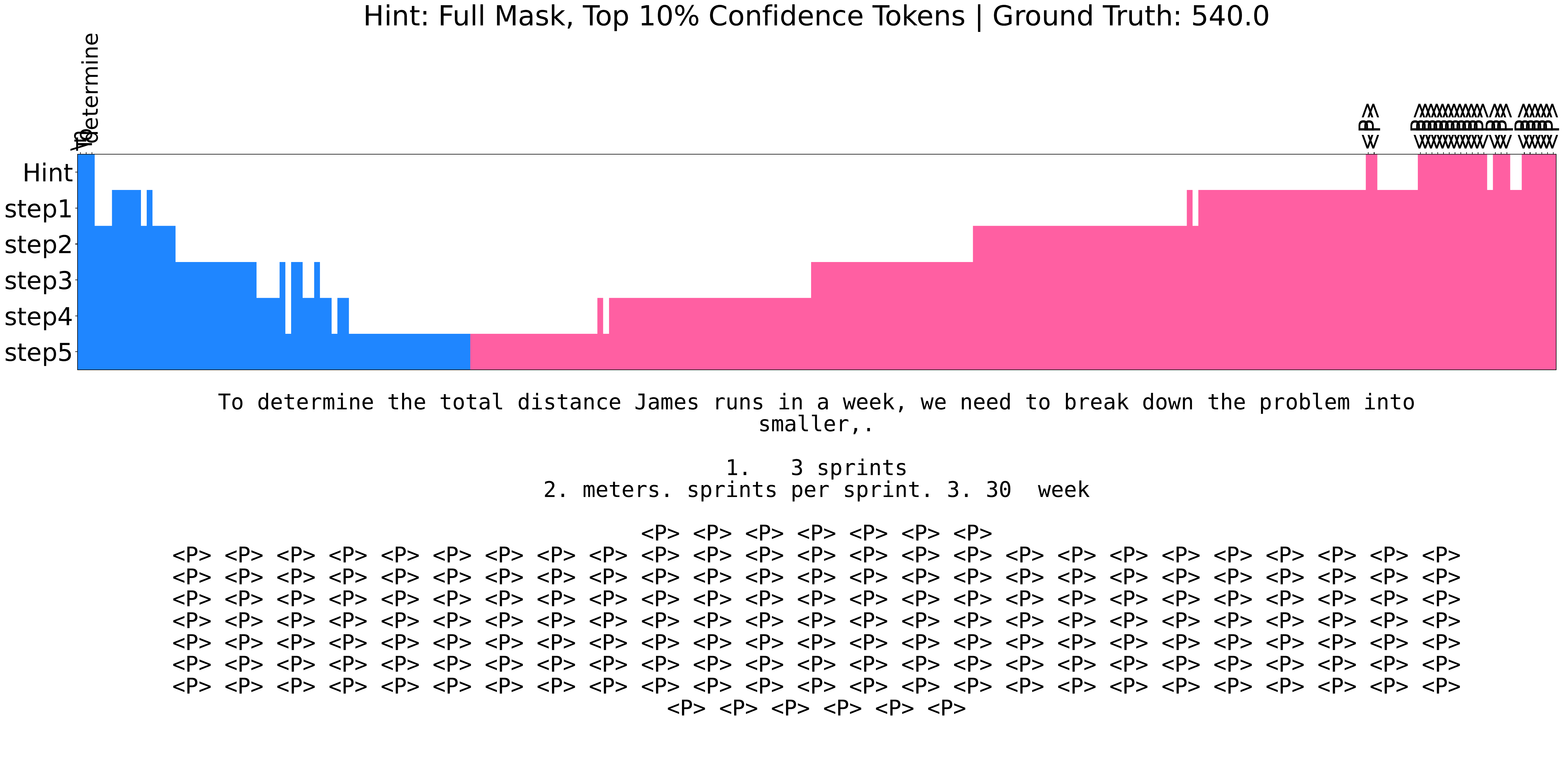}

    \caption{\textbf{Failure of confident hint initialization.} Hint initialization from naive forward generation by retaining the top 10\% most confident tokens.
}
    \label{fig:hint_top10_1step}
\end{figure}

For instance, Figure~\ref{fig:hint_top10_1step} initializes the hint by retaining the top 10\% most confident tokens selected via a conventional top-$k$ strategy. 
Because these tokens tend to be clustered rather than dispersed, this initialization maximizes the mismatch between the uniform masking objective used during training and the unmasking process at inference time, leading to collapsed samples. 
This collapse resembles the "After-EoT collapse" phenomenon reported in prior work~\cite{hex}, where padding tokens accumulate in reverse order. 
Furthermore, since the top-10\% selection is deterministic, it inherently limits sample diversity, thereby severely constraining the model’s capacity for self-correction.

\clearpage
 
\begin{figure}[h]
    \centering
    \includegraphics[width=\columnwidth]{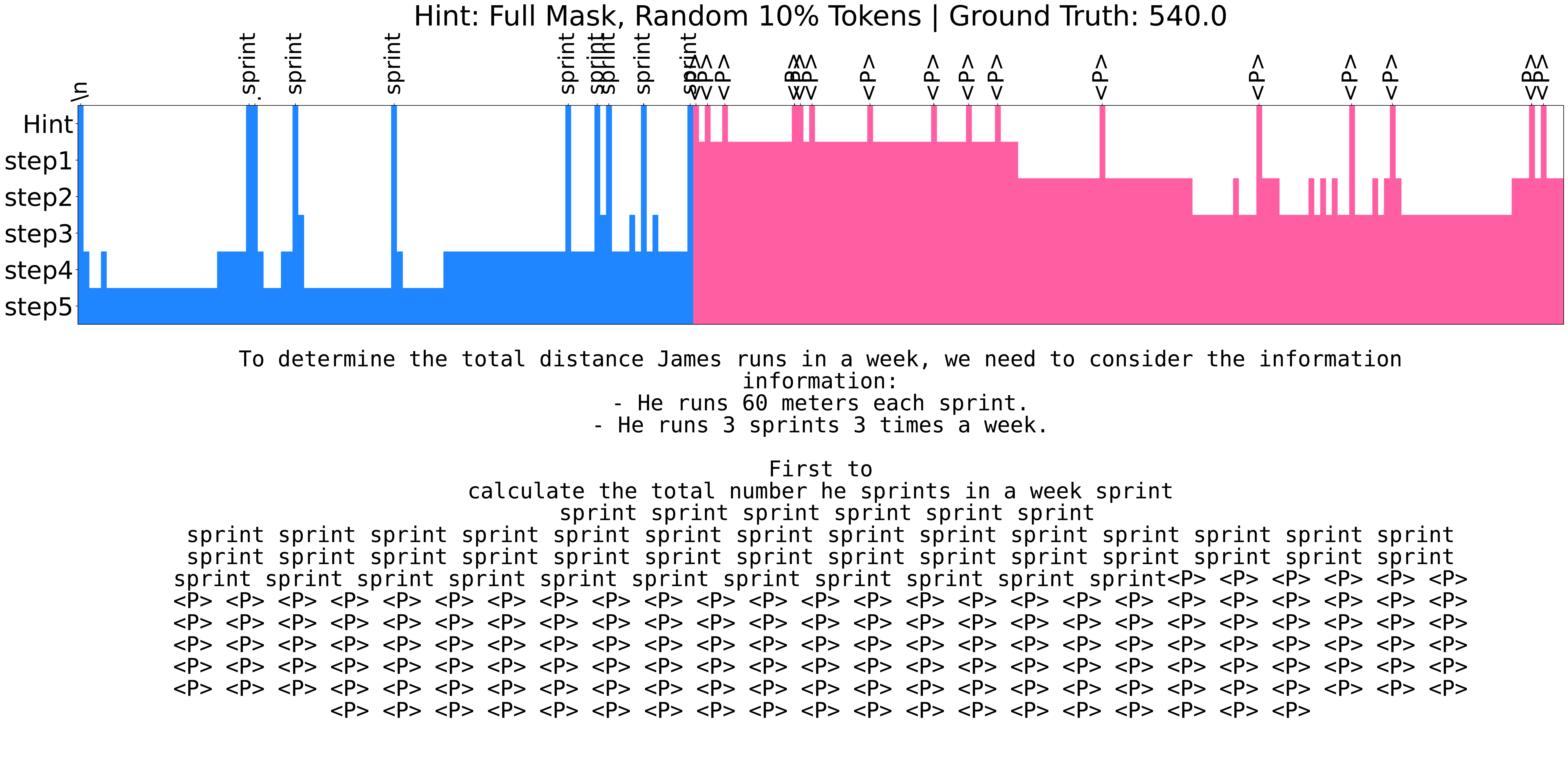}

    \caption{\textbf{Failure of random hint initialization.} Hint initialization from naive forward generation by retaining a uniform random 10\% of tokens.
}
    \label{fig:hint_rand10_1step}
\end{figure}

Figure~\ref{fig:hint_rand10_1step} attempts to mitigate this issue by uniformly retaining 10\% of tokens sampled from the forward probability distribution at an early step. 
However, due to the instability of the forward distribution in the early stages, repeated collapse occurs within the hint itself, and the subsequent sampling process is further degraded through error propagation, ultimately ruining the generated samples.
\clearpage

\begin{figure}[h]
    \centering
    \includegraphics[width=\columnwidth]{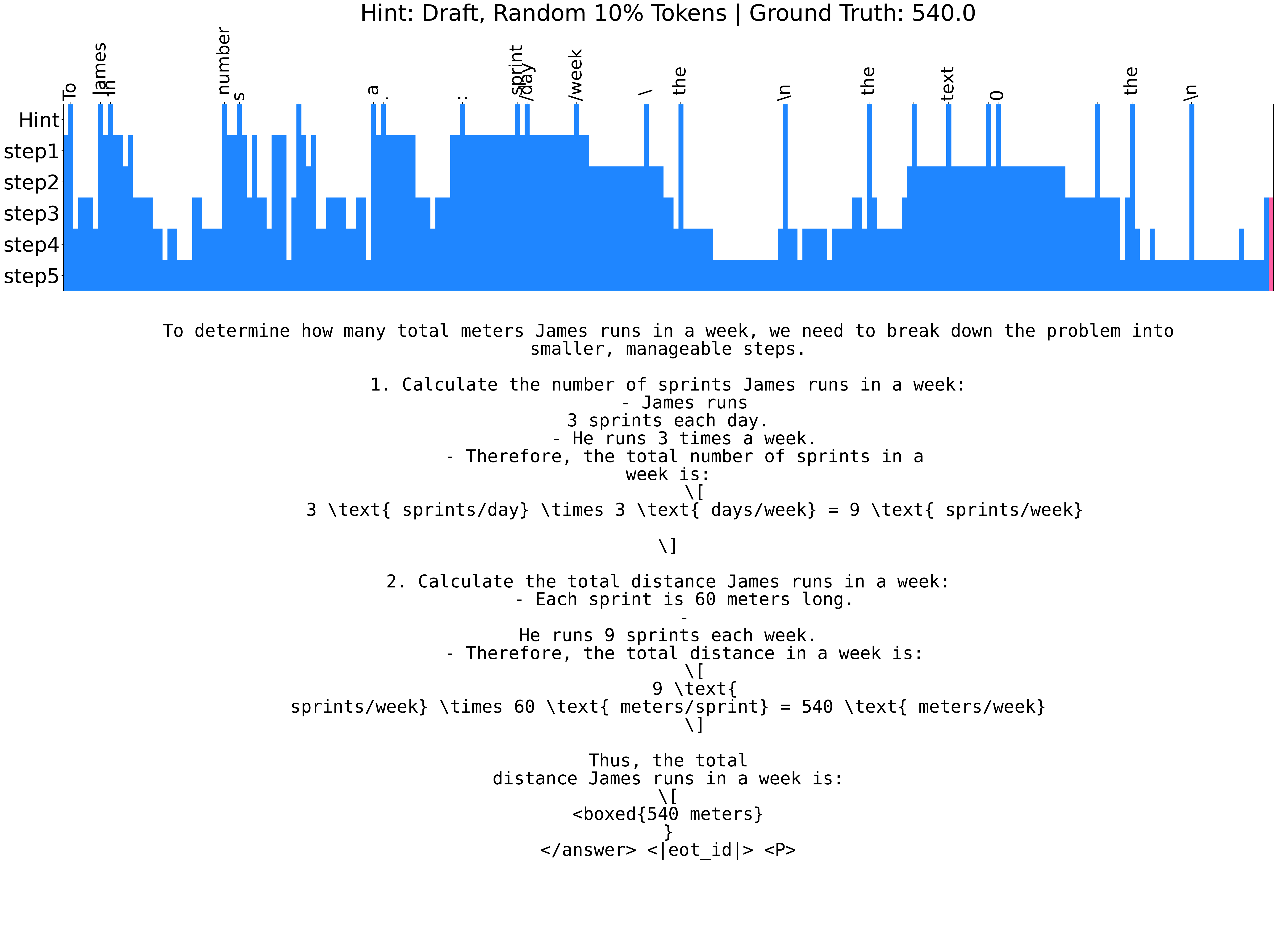}

    \caption{\textbf{Effective initialization with Renoise Consistency.} Hint initialization using Renoise Consistency by retaining a uniform random 10\% of tokens from a previously generated sample.
}
    \label{fig:hint_ours}
\end{figure}

In contrast, Figure~\ref{fig:hint_ours} illustrates our proposed hint initialization strategy. 
Uniformly retaining a random 10\% of tokens from a readily generated sample is compatible with the outputs of any decoding method. 
This approach not only restores the original quality within just five steps but also enables self-correction by increasing the diversity of the hint context. 
We ensure this diversity efficiently through the method illustrated in Figure~\ref{fig:method_overall_detail}b.
\clearpage

\begin{figure*}[h]
    \centering

    \begin{subfigure}{\textwidth}
        \centering
        \includegraphics[width=0.45\linewidth]{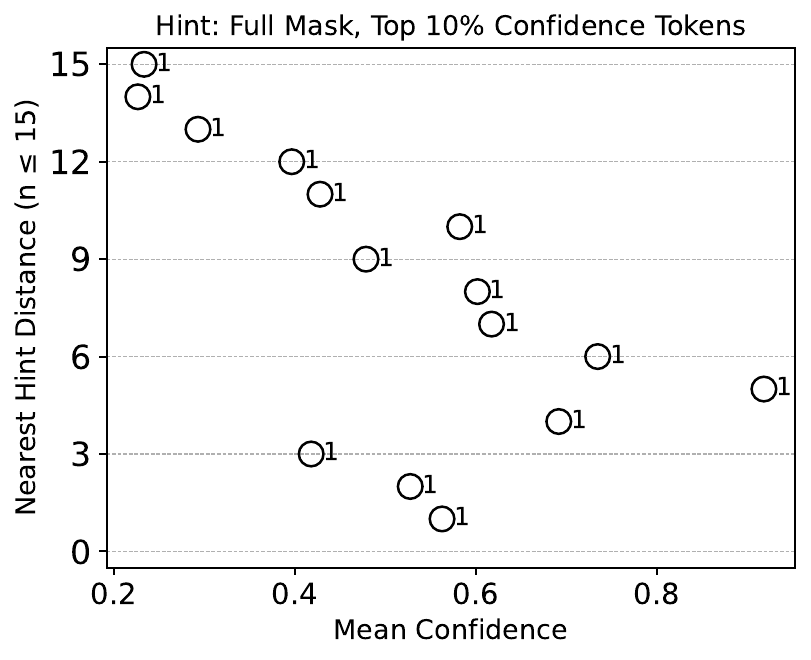}
        \caption{Top-10\%}
    \end{subfigure}

    \vspace{0.5em}

    \begin{subfigure}{\textwidth}
        \centering
        \includegraphics[width=0.45\linewidth]{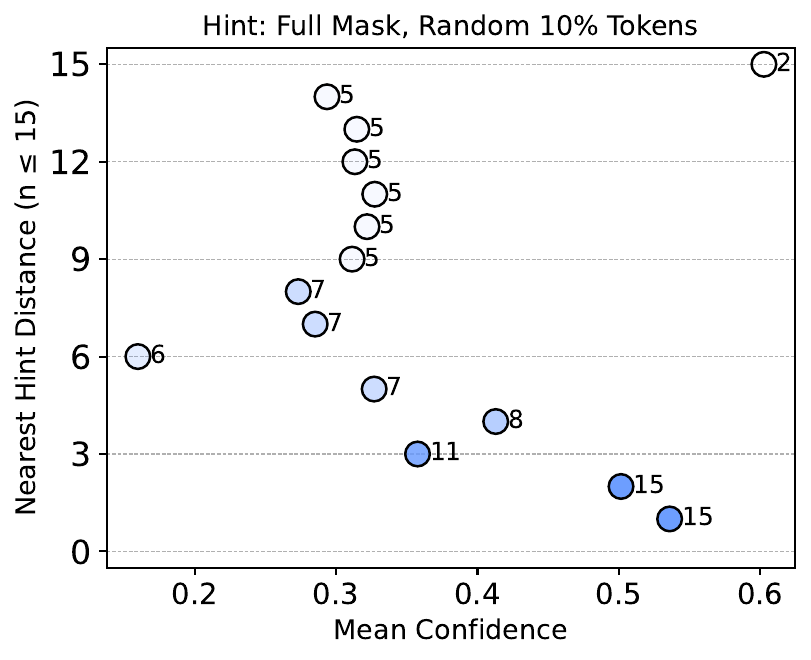}
        \caption{Random 10\%}
    \end{subfigure}

    \vspace{0.5em}

    \begin{subfigure}{\textwidth}
        \centering
        \includegraphics[width=0.45\linewidth]{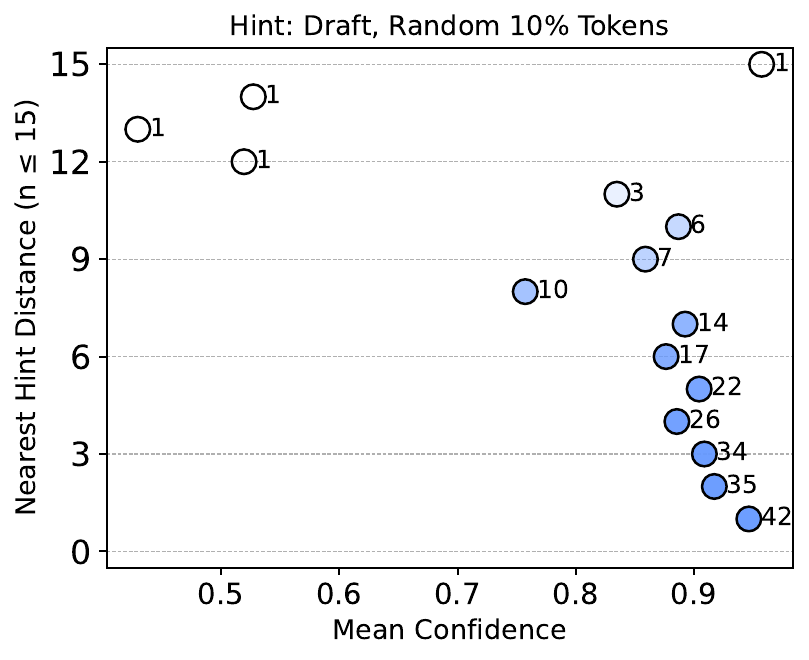}
        \caption{Ours}
    \end{subfigure}

    \caption{\textbf{Token confidence under different hint initializations.}
Renoise Consistency achieves consistently higher confidence for tokens to be unmasked compared to alternative hint initialization strategies.}
    \label{fig:hint_comparison}
\end{figure*}

Furthermore, Figure~\ref{fig:hint_comparison} shows that the majority of tokens to be unmasked in (a) and (b) exhibit significantly lower confidence compared to those in (c). 
This indicates that simple scattering in hint construction alone is insufficient to achieve the goal of few-step full-diffusion reconstruction, thereby highlighting the effectiveness of our ReCon framework.

\clearpage

\subsection{Performance with Varying Numbers of Candidates and Steps}\label{app:N_steps_ablation}
\begin{table}[h]
\centering
\footnotesize
\setlength{\tabcolsep}{3.0pt}
\renewcommand{\arraystretch}{1.05}

\caption{\textbf{Effect of the number of candidates in ReCon.}}
\vspace{0.05in}
\label{tab:ablation_n}

\begin{tabular}{l|
  r r
  r r
  r r
  r r}
\toprule

\multirow{2}{*}{\textbf{Method}}
& \multicolumn{2}{c}{\textbf{GSM8K}}
& \multicolumn{2}{c}{\textbf{ARC-C}}
& \multicolumn{2}{c}{\textbf{TruthfulQA}}
& \multicolumn{2}{c}{\textbf{MATH}} \\
\cmidrule(lr){2-3}\cmidrule(lr){4-5}\cmidrule(lr){6-7}\cmidrule(lr){8-9}
& Acc $\uparrow$ & Steps $\downarrow$
& Acc $\uparrow$ & Steps $\downarrow$
& Acc $\uparrow$ & Steps $\downarrow$
& Acc $\uparrow$ & Steps $\downarrow$ \\
\midrule

\multicolumn{9}{c}{\textbf{LLaDA}} \\
\midrule

draft + ReCon (N = 3, 5 steps)
& 78.85 & 74.63
& 79.35 & 50.06
& 52.05 & 47.56
& 32.60 & 88.64 \\

draft + ReCon (N = 6, 5 steps)
& 80.14 & 74.63
& 81.48 & 50.06
& 52.05 & 47.56
& 35.20 & 88.64 \\

draft + ReCon (N = 9, 5 steps)
& 80.52 & 74.63
& 81.66 & 50.06
& 52.63 & 47.56
& 34.60 & 88.64 \\

draft + ReCon (N = 12, 5 steps)
& 80.29 & 74.63
& 81.31 & 50.06
& 51.90 & 47.56
& 35.40 & 88.64 \\

draft + ReCon (N = 15, 5 steps)
& 81.05 & 74.63
& 81.06 & 50.06
& 53.36 & 47.56
& 35.60 & 88.64 \\

\midrule
\multicolumn{9}{c}{\textbf{DREAM}} \\
\midrule

draft + ReCon (N = 3, 5 steps)
& 70.51 & 82.61
& 79.69 & 71.23
& 54.09 & 67.62
& 32.60 & 94.91 \\

draft + ReCon (N = 6, 5 steps)
& 77.56 & 82.61
& 86.52 & 71.23
& 59.36 & 67.62
& 33.80 & 94.91 \\

draft + ReCon (N = 9, 5 steps)
& 77.94 & 82.61
& 88.23 & 71.23
& 60.96 & 67.62
& 37.20 & 94.91 \\

draft + ReCon (N = 12, 5 steps)
& 79.00 & 82.61
& 87.97 & 71.23
& 59.36 & 67.62
& 37.00 & 94.91 \\

draft + ReCon (N = 15, 5 steps)
& 78.39 & 82.61
& 87.88 & 71.23
& 59.50 & 67.62
& 38.00 & 94.91 \\

\bottomrule
\end{tabular}
\end{table}

\begin{table}[h]
\centering
\footnotesize
\setlength{\tabcolsep}{3.0pt}
\renewcommand{\arraystretch}{1.05}

\caption{\textbf{Effect of the number of steps in ReCon.}}
\label{tab:ablation_steps}
\vspace{0.05in}

\begin{tabular}{l|
  r r
  r r
  r r
  r r}
\toprule

\multirow{2}{*}{\textbf{Method}}
& \multicolumn{2}{c}{\textbf{GSM8K}}
& \multicolumn{2}{c}{\textbf{ARC-C}}
& \multicolumn{2}{c}{\textbf{TruthfulQA}}
& \multicolumn{2}{c}{\textbf{MATH}} \\
\cmidrule(lr){2-3}\cmidrule(lr){4-5}\cmidrule(lr){6-7}\cmidrule(lr){8-9}
& Acc $\uparrow$ & Steps $\downarrow$
& Acc $\uparrow$ & Steps $\downarrow$
& Acc $\uparrow$ & Steps $\downarrow$
& Acc $\uparrow$ & Steps $\downarrow$ \\
\midrule

\multicolumn{9}{c}{\textbf{LLaDA}} \\
\midrule

draft + ReCon (N = 15, 1 step)
& 73.31 & 70.63
& 80.46 & 46.06
& 51.32 & 43.56
& 30.00 & 84.64 \\

draft + ReCon (N = 15, 5 steps)
& 81.05 & 74.63
& 81.06 & 50.06
& 53.36 & 47.56
& 35.60 & 88.64 \\

draft + ReCon (N = 15, 10 steps)
& 80.82 & 79.63
& 81.83 & 55.06
& 53.51 & 52.56
& 36.00 & 93.64 \\

draft + ReCon (N = 15, 15 steps)
& 81.05 & 84.63
& 83.45 & 60.06
& 53.95 & 57.56
& 36.20 & 98.64 \\

draft + ReCon (N = 15, 20 steps)
& 81.35 & 89.63
& 84.56 & 65.06
& 54.09 & 62.56
& 35.80 & 103.64 \\

\midrule
\multicolumn{9}{c}{\textbf{DREAM}} \\
\midrule

draft + ReCon (N = 15, 1 step)
& 48.67 & 78.61
& 86.43 & 67.23
& 57.75 & 63.62
& 25.20 & 90.91 \\

draft + ReCon (N = 15, 5 steps)
& 78.39 & 82.61
& 87.88 & 71.23
& 59.50 & 67.62
& 38.00 & 94.91 \\

draft + ReCon (N = 15, 10 steps)
& 79.30 & 87.61
& 88.05 & 76.23
& 58.92 & 72.62
& 39.80 & 99.91 \\

draft + ReCon (N = 15, 15 steps)
& 79.83 & 92.61
& 88.31 & 81.23
& 60.38 & 77.62
& 40.00 & 104.91 \\

draft + ReCon (N = 15, 20 steps)
& 79.83 & 97.61
& 88.05 & 86.23
& 60.23 & 82.62
& 40.60 & 109.91 \\

\bottomrule
\end{tabular}
\end{table}

Tables~\ref{tab:ablation_n} and \ref{tab:ablation_steps} illustrate the impact of ReCon under different numbers of candidate samples and full-space diffusion reconstruction steps, as analyzed in Section~\ref{sec:ablations}. The numerical results indicate performance gains with additional computational cost, and we select a cost-efficient configuration while retaining strong performance as our representative setting (N = 15, 5 steps).
\clearpage

\subsection{Effectiveness of Anchor Initialization}

\begin{table}[h]
\centering
\setlength{\tabcolsep}{1.5pt}
\renewcommand{\arraystretch}{0.92}

\caption{\textbf{Effectiveness of ReCon’s hint initialization strategy.} ReCon enables voting over high-quality samples by injecting diverse post-hoc renoising patterns into generated outputs. The top 10\% is selected based on confidence scores.}
\vspace{3mm}
\label{tab:recon}

\resizebox{0.8\columnwidth}{!}{%
{\fontsize{5.6}{6.3}\selectfont
\begin{tabular}{l|c|cccc}
\toprule
Method (source $\rightarrow$ strategy)
& vote
& GSM8K
& ARC-C
& TruthfulQA
& MATH \\
\midrule

\multicolumn{6}{c}{\textbf{LLaDA}} \\
\midrule

(a) 1 step $\rightarrow$ top 10\% hint
& --
& 16.91 & 3.84 & 1.46 & 12.20 \\

(b) 1 step $\rightarrow$ random 10\% hint
& \checkmark
& 46.47 & 66.72 & 41.81 & 22.60 \\

(c) ABD $\rightarrow$ top 10\% hint
& --
& 58.00 & 76.11 & 48.54 & 23.60 \\

\rowcolor{gray!15}
\textbf{(d) ABD $\rightarrow$ ReCon}
& \checkmark
& \textbf{80.74} & \textbf{80.63} & \textbf{51.61} & \textbf{35.80} \\

\midrule
\multicolumn{6}{c}{\textbf{DREAM}} \\
\midrule

(a) 1 step $\rightarrow$ top 10\% hint
& --
& 2.35 & 0.00 & 0.00 & 0.80 \\

(b) 1 step $\rightarrow$ random 10\% hint
& \checkmark
& 21.91 & 31.40 & 11.84 & 12.60 \\

(c) ABD $\rightarrow$ top 10\% hint
& --
& 33.43 & 63.48 & 43.57 & 17.00 \\

\rowcolor{gray!15}
\textbf{(d) ABD $\rightarrow$ ReCon}
& \checkmark
& \textbf{78.39} & \textbf{87.88} & \textbf{59.50} & \textbf{38.00} \\

\bottomrule
\end{tabular}
}%
}%
\end{table}

Table~\ref{tab:recon} presents an ablation study on hint context construction. 
(a) and (b) use one-step-forwarded full-mask samples, while (c) and (d) use a draft generated by ABD as hint source.
Concentrated high-confident hints generated by using the prediction from the full mask in (a) fail to control both quality and diversity, leading to a complete performance collapse to 0\%.
Random selection in (b) slightly improves performance but still fails to preserve generation quality, due to the low quality of anchor tokens.
By leveraging the draft as hint source, the performance is significantly increased, but the deterministic hints in (c) lack diversity.
In contrast, ReCon’s post-hoc renoising pattern injection (d) enables diversity with preserved quality, thereby unlocking effective self-correction. 
In particular, the qualitative examples in Appendix~\ref{app:hint_comparison} provide a stark contrast between the collapse and success of reconstruction processes under different hint contexts. 
\clearpage

\subsection{Uncertainty-Aware Pre-Masking}\label{app:u2u qualitative}

\begin{figure*}[h]
    \centering
    \begin{subfigure}{0.48\textwidth}
        \centering
        \includegraphics[width=\linewidth]{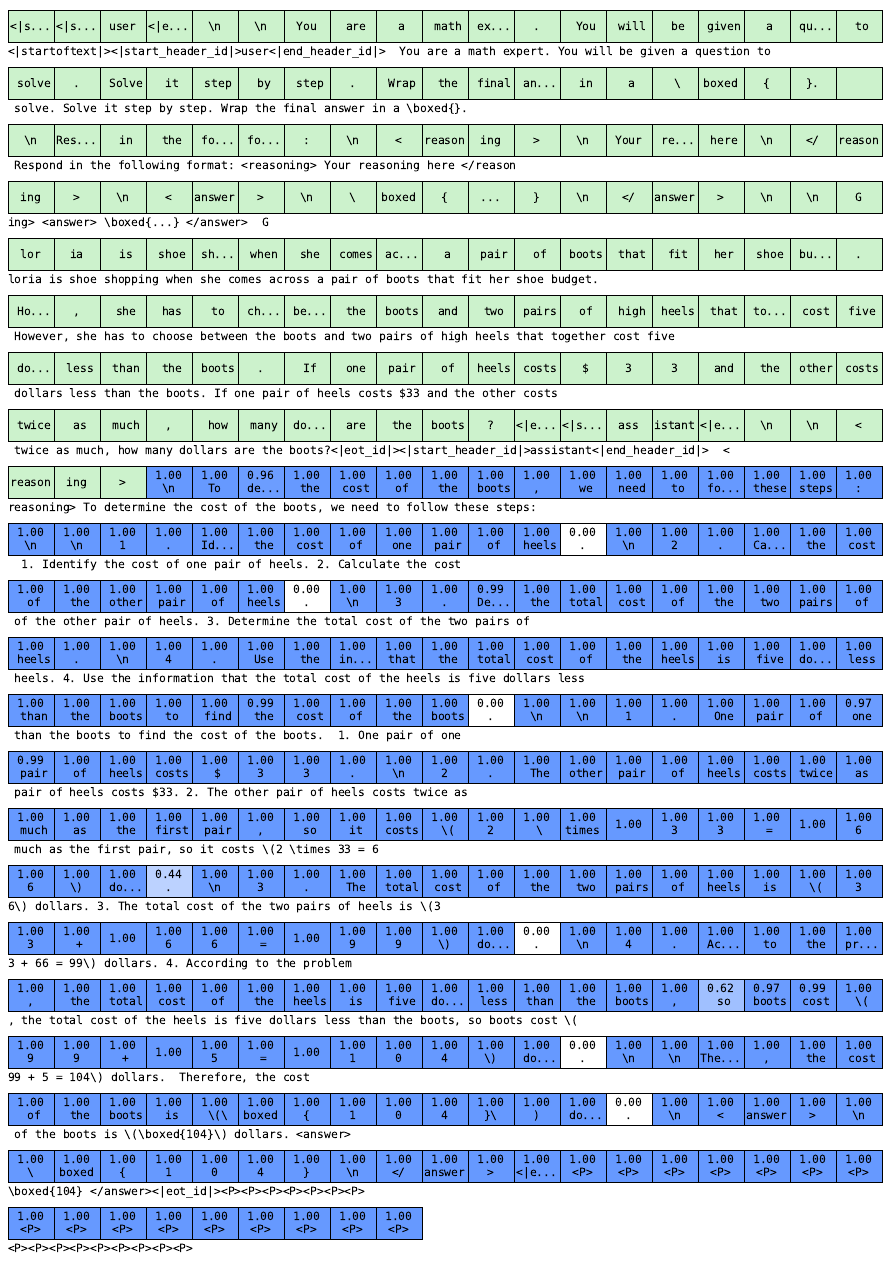}
    \end{subfigure}
    \hfill
    \begin{subfigure}{0.48\textwidth}
        \centering
        \includegraphics[width=\linewidth]{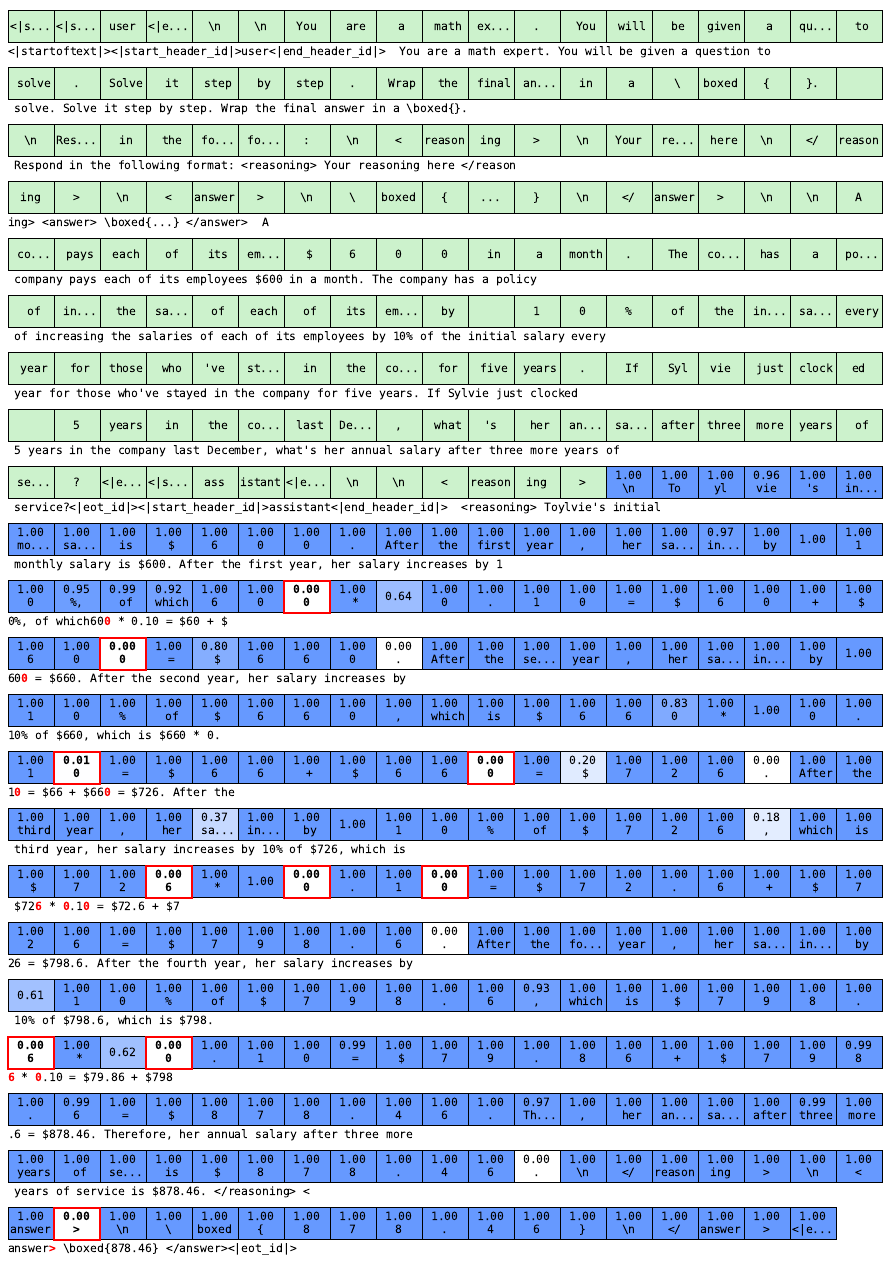}
    \end{subfigure}
    \caption{\textbf{Error propagation detection capability of UPM.}
By performing a single forward pass on a fully unmasked sample (\textit{i.e.}, without any masking), DLMs can identify positions where reasoning errors occur based on their bidirectional contextual understanding. For instance, in scenarios where error propagation happens (right), the confidence of error-related key contextual information tokens drops dramatically (below 0.1). By excluding these positions from the hint context, the robustness of Renoise Consistency can be strengthened. In contrast, when correct reasoning and answers are generated (left), the confidence of the key contextual information tokens remains nearly unchanged.}
    \label{fig:u2u_qualitative}
\end{figure*}

When performing a single forward pass on maskless (\textit{i.e.}, fully unmasked) samples generated by various decoding strategies, the resulting probability distributions vary significantly depending on the location and amount of erroneous tokens.
As illustrated in Figure~\ref{fig:u2u_qualitative}, DLMs are able to identify positions where reasoning errors occur by leveraging their bidirectional contextual understanding.
Meanwhile, we empirically observe that both \texttt{LLaDA 8B Instruct} and \texttt{Dream 7B Instruct} consistently assign low confidence to the "." (period) token, which we attribute to issues in the datasets used during training. 
However, this token is not related to contextual information and does not substantially contribute to error propagation detection, and is therefore not considered in UPM masking.

\clearpage


\subsection{Performance with Varying Numbers of bottom-$u$ Tokens of UPM}\label{app:bottom_u}
\begin{table}[h]
\centering
\small
\setlength{\tabcolsep}{3.0pt}
\renewcommand{\arraystretch}{1.05}

\caption{\textbf{Sensitivity analysis of UPM.}
Effect of the choice of bottom-$u$ tokens on performance.}
\vspace{0.05in}
\label{tab:ablation_bottom_u}

\resizebox{0.8\columnwidth}{!}{%
\begin{tabular}{l|
  r r r
  r r r}
\toprule

\multirow{2}{*}{\textbf{Model}}
& \multicolumn{3}{c}{\textbf{TruthfulQA}}
& \multicolumn{3}{c}{\textbf{MATH}} \\
\cmidrule(lr){2-4}\cmidrule(lr){5-7}
& Acc $\uparrow$ & Lat. $\downarrow$ & Steps $\downarrow$
& Acc $\uparrow$ & Lat. $\downarrow$ & Steps $\downarrow$ \\
\midrule

\multicolumn{7}{c}{\textbf{LLaDA}} \\
\midrule

$u=0$
& 50.58 & 2.05 {\scriptsize($\times$1.00)} & 55.57 {\scriptsize($\times$1.00)}
& 33.60 & 7.30 {\scriptsize($\times$1.00)} & 92.53 {\scriptsize($\times$1.00)} \\

$u=3$
& 51.61 & 2.06 {\scriptsize($\times$1.00)} & 56.57 {\scriptsize($\times$1.02)}
& 34.20 & 7.33 {\scriptsize($\times$1.00)} & 93.53 {\scriptsize($\times$1.01)} \\

$u=6$
& 52.34 & 2.06 {\scriptsize($\times$1.00)} & 56.57 {\scriptsize($\times$1.02)}
& 33.80 & 7.33 {\scriptsize($\times$1.00)} & 93.53 {\scriptsize($\times$1.01)} \\

$u=9$
& 52.78 & 2.07 {\scriptsize($\times$1.01)} & 56.57 {\scriptsize($\times$1.02)}
& 35.40 & 7.33 {\scriptsize($\times$1.00)} & 93.53 {\scriptsize($\times$1.01)} \\

$u=12$
& 53.07 & 2.07 {\scriptsize($\times$1.01)} & 56.57 {\scriptsize($\times$1.02)}
& 34.60 & 7.32 {\scriptsize($\times$1.00)} & 93.53 {\scriptsize($\times$1.01)} \\

$u=15$
& 52.92 & 2.06 {\scriptsize($\times$1.00)} & 56.57 {\scriptsize($\times$1.02)}
& 35.00 & 7.31 {\scriptsize($\times$1.00)} & 93.53 {\scriptsize($\times$1.01)} \\

\bottomrule
\end{tabular}%
}
\end{table}

Table~\ref{tab:ablation_bottom_u} shows that a broad range of $u$ values (3--15) consistently improves performance over $u=0$. This result validates the proposed UPM approach and demonstrates that the performance gain is not due to a specific hyperparameter choice.

\subsection{Examples of Anchor Token Types}
\label{app:categories}

\definecolor{tokInduced}{HTML}{D62728}   
\definecolor{tokFormat}{HTML}{E8741C}    
\definecolor{tokReason}{HTML}{C9A400}    
\definecolor{tokInput}{HTML}{2CA02C}     
\definecolor{tokLexical}{HTML}{1F77B4}   
\newcommand{\tokI}[1]{\textcolor{tokInduced}{\textbf{#1}}}
\newcommand{\tokF}[1]{\textcolor{tokFormat}{\textbf{#1}}}
\newcommand{\tokR}[1]{\textcolor{tokReason}{\textbf{#1}}}
\newcommand{\tokN}[1]{\textcolor{tokInput}{\textbf{#1}}}
\newcommand{\tokL}[1]{\textcolor{tokLexical}{\textbf{#1}}}

\noindent\textcolor{tokInduced}{\textbf{Induced numerical.}} Digits of intermediate values the draft computed itself.\\
\texttt{Half of them were Trekking bikes, so he sold 300/2 = \tokI{150} Trekking bikes.} \texttt{The difference between the weekly electric bill before and after is \$\tokI{147} - \$\tokI{126} = \$\tokI{21}.} \texttt{So, it costs \$\tokI{65,990} more to repave Lewis' street than Monica's street.} \texttt{Remaining play count for the first DVD = 1000 - 356 = \tokI{644} times.}

\noindent\textcolor{tokFormat}{\textbf{Formatting.}} Punctuation, delimiters, and markup that carry format information.\\
\texttt{Each quarter is worth \tokF{\$}0.25\tokF{,} and there are 32 quarters\tokF{.}}\\
\texttt{Total cost of purchased fruits = \tokF{\$}1.50 + \tokF{\$}2.00 + \tokF{\$}3.00 + \tokF{\$}3.75 = \tokF{\$}9.25}\\
\texttt{So\tokF{,} 50,000 - \tokF{(}8,000 + 4,000 + 24,000\tokF{)} = 50,000 - 36,000 = 14,000 bars\tokF{.}}\\
\texttt{Igor gathered half as many test tubes as requested\tokF{:} so he gathered 16 / 2 = 8 test tubes\tokF{.}}

\noindent\textcolor{tokReason}{\textbf{Reasoning-structure.}} Operators and relation words that fix how quantities are combined.\\
\texttt{60 milliliters from ice cubes \tokR{+} 5 milliliters from cream \tokR{=} 65 milliliters.} \texttt{The daily cost after adding the new device is 14 kilowatts \tokR{*} \$1.50 \tokR{per} kilowatt-hour \tokR{=} \$21 \tokR{per} day.}\\
\texttt{Profit \tokR{=} Total revenue for 10 jars \tokR{-} Total cost for 10 jars \tokR{=} \$500 \tokR{-} \$440 \tokR{=} \$60.}\\
\texttt{\tokR{Since} he buys 2 pairs of shoes a month, he buys 12 \tokR{*} 2 \tokR{=} 24 pairs of shoes in a year.}

\noindent\textcolor{tokInput}{\textbf{Input numerical.}} Numbers restated from the problem rather than computed.\\
\texttt{Total cost for Lewis' street = \tokN{490} meters * \$\tokN{194}/meter = \$95,060.} \texttt{Gissela's truck can haul \tokN{4,000} pounds of gravel.}\\
\texttt{Next, John decides to pay off his debts using \tokN{60}\% of the loan amount.} \texttt{The total cost of the house and the lot is \$\tokN{120,000}, so we can write the equation L + \tokN{3}L = \tokN{120,000}.}

\noindent\textcolor{tokLexical}{\textbf{Local lexical.}} Words that constrain the wording but not the logic.\\
\texttt{The \tokL{company} sold 4000 \tokL{gallons} of \tokL{milk} at \$3.5 per \tokL{gallon}.}\\
\texttt{\tokL{Gissela}'s \tokL{truck} can haul 4,000 \tokL{pounds} of \tokL{gravel}.}\\
\texttt{\tokL{Andrea} has 44 + 52 = 96 \tokL{apples} and 48 / 2 = 24 \tokL{bananas}.}\\
\texttt{\tokL{Saanvi} combines 14 \tokL{mL} of the first \tokL{medicine} with 3 times that amount of the second \tokL{medicine}.}

\clearpage

\section{Additional Analyses}\label{sec:ablations}

\begin{table}[h]
\centering

\setlength{\tabcolsep}{4.0pt}
\renewcommand{\arraystretch}{1.05}

\caption{\textbf{Effect of renoise rate (R) in ReCon.}}
\vspace{0.05in}
\label{tab:renoise_ablation}

\begin{tabular}{c|c c c c}
\toprule
\textbf{R}
& \textbf{GSM8K}
& \textbf{ARC-C}
& \textbf{TruthfulQA}
& \textbf{MATH} \\
\midrule

\multicolumn{5}{c}{\textbf{LLaDA}} \\
\midrule

0.9
& \textbf{81.05} & \textbf{81.06} & \textbf{53.36} & \textbf{35.60} \\

0.7 
& 79.08 & \underline{80.89} & \underline{52.78} & \underline{33.60} \\

0.5 
& \underline{79.15} & 80.55 & 52.05 & 33.40 \\

0.3
& 79.00 & 80.46 & \underline{52.78} & 32.80 \\

0.1
& 79.08 & 80.12 & 52.05 & 32.80 \\

\midrule
\multicolumn{5}{c}{\textbf{DREAM}} \\
\midrule

0.9
& \textbf{78.39} & \textbf{87.88} & \underline{59.50} & \textbf{38.00} \\

0.7
& \underline{76.65} & \underline{86.26} & \textbf{59.65} & \underline{36.80} \\

0.5
& 76.19 & 85.92 & \textbf{59.65} & 35.40 \\

0.3
& 75.97 & 85.92 & 59.21 & 35.80 \\

0.1
& 76.04 & 85.84 & 58.92 & 35.60 \\

\bottomrule
\end{tabular}
\vspace{-0.1in}
\end{table}

\begin{figure}[h]
    \centering
    \includegraphics[width=\columnwidth]{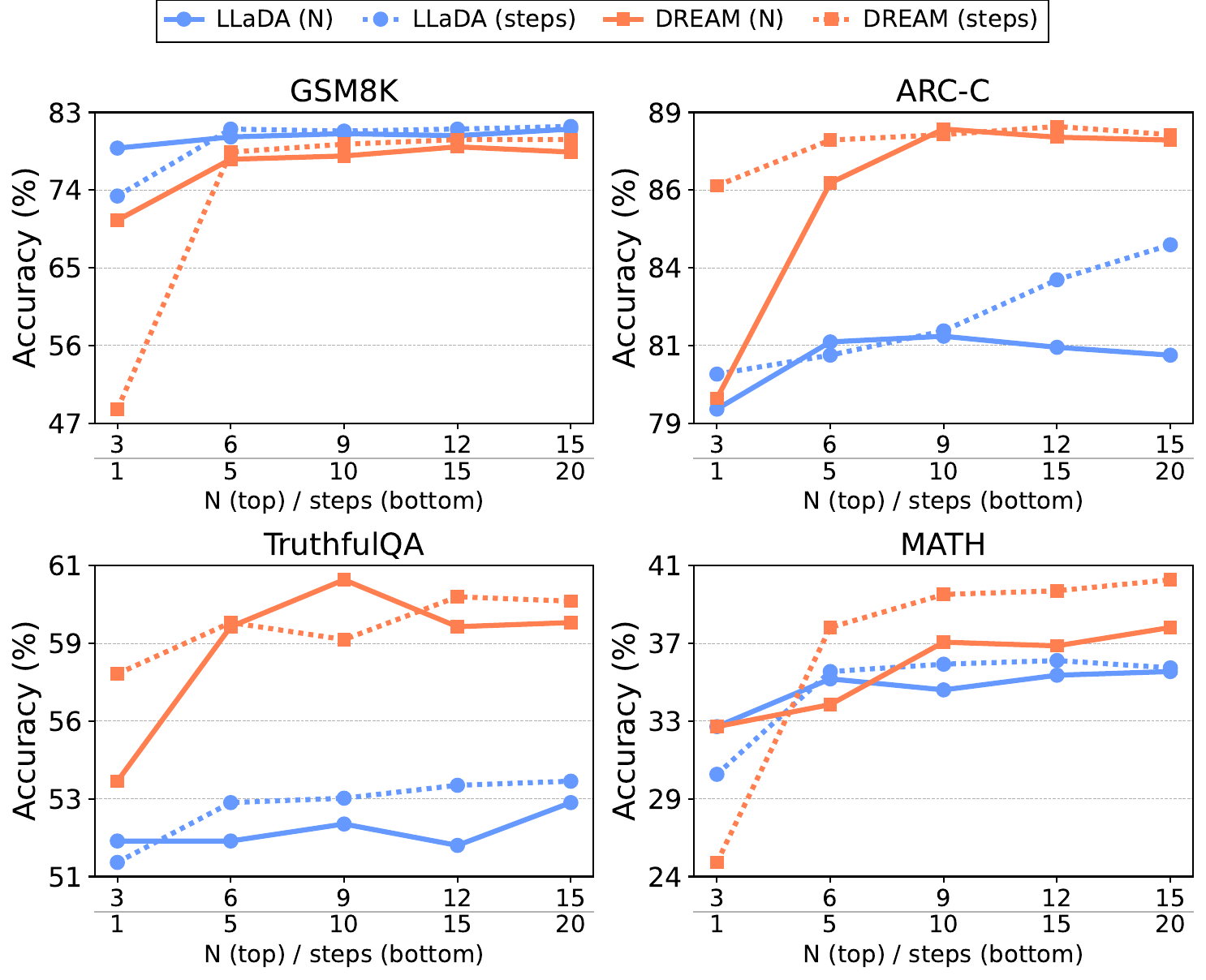}
    \caption{\textbf{Accuracy variation with respect to the number of candidates (N) and the number of full-space diffusion steps (steps) in ReCon.} The top x-ticks correspond to N with steps = 5, while the bottom x-ticks corresponds to the number of steps with N = 15. See Appendix~\ref{app:N_steps_ablation} for full information.}
    \label{fig:N_ablation}
\end{figure}

Table~\ref{tab:renoise_ablation} studies renoising effects, and Figure~\ref{fig:N_ablation} shows sample and step effects.
As shown in Table~\ref{tab:renoise_ablation}, increasing the renoise rate (\textit{i.e.}, minimizing the hint context) enables DLMs to explore more diverse correction possibilities, thereby improving the quality of self-correction.
Figure~\ref{fig:N_ablation} illustrates the performance gains achieved by explicitly increasing the number of correction candidates or by increasing the number of full-space diffusion reconstruction steps. 
Notably, the few-step reconstruction strategy yields drastic quality improvements with only five steps, leading us to adopt 5 steps as our default baseline. 
Consequently, ReCon consistently achieves stable performance improvements by incurring only an additional cost of 6 steps (1 step UPM + 5 steps), regardless of the decoding strategy (Table~\ref{tab:main}).

\section{Evaluation on Additional Models and Datasets}
\subsection{Additional Performance Comparison on LLaDA 1.5}\label{app:llada1.5}

\begin{table}[h]
\centering
\scriptsize
\setlength{\tabcolsep}{3pt}
\renewcommand{\arraystretch}{1.08}

\caption{\textbf{Evaluation on LLaDA 1.5.} Values denote accuracy (\%) and number of steps.}
\vspace{0.05in}
\label{tab:compact_steps}

\resizebox{\columnwidth}{!}{%
\begin{tabular}{l|
cc@{\hspace{4pt}}
cc@{\hspace{4pt}}
cc@{\hspace{4pt}}
cc}
\toprule
\multirow{2}{*}{\textbf{Method}}
& \multicolumn{2}{c}{\textbf{GSM8K}}
& \multicolumn{2}{c}{\textbf{MATH}}
& \multicolumn{2}{c}{\textbf{ARC-C}}
& \multicolumn{2}{c}{\textbf{TruthfulQA}} \\
\cmidrule(lr){2-3}
\cmidrule(lr){4-5}
\cmidrule(lr){6-7}
\cmidrule(lr){8-9}
& \acc & \steps
& \acc & \steps
& \acc & \steps
& \acc & \steps \\
\midrule

Semi-AR
& 80.14 & 128
& 32.80 & 128
& 79.95 & 128
& 51.02 & 128 \\

Self-Refine
& 80.52{\accdelta{0.38}} & 384{\accdropmult{3.00}}
& 31.80{\accdrop{1.00}} & 384{\accdropmult{3.00}}
& 81.57{\accdelta{1.62}} & 384{\accdropmult{3.00}}
& 50.44{\accdrop{0.58}} & 384{\accdropmult{3.00}} \\

\rowcolor{gray!15}
\textbf{Ours (ABD + ReCon)}
& \textbf{82.49}\accdelta{2.35} & \textbf{90.44}\ratio{0.71}
& \textbf{36.00}\accdelta{3.20} & \textbf{106.26}\ratio{0.83}
& \textbf{84.30}\accdelta{4.35} & \textbf{78.05}\ratio{0.61}
& \textbf{53.80}\accdelta{2.78} & \textbf{76.73}\ratio{0.60} \\

\bottomrule
\end{tabular}%
}
\end{table}
LLaDA 1.5~\cite{llada1.5} improves performance by applying Variance-Reduced Preference Optimization (VRPO) to LLaDA-8B-Instruct~\citep{llada}. We show that ReCon not only significantly outperforms Self-Refine~\cite{selfrefine} on LLaDA 1.5 as well, but also requires up to 5× fewer forward steps.

\subsection{Evaluation of Open-Ended Generation}\label{app:openended}

We evaluate not only the reasoning capability of ABD + ReCon, but also its performance on instruction-based open-ended text generation. The evaluation results are shown in Table~\ref{tab:openended}. Unlike reasoning tasks, where predictions can be parsed and aggregated through majority voting, parsing is difficult in open-ended text generation. Therefore, we leverage a key advantage of UPM (section~\ref{sec:4.2}) — namely, its ability to assign very low confidence to uncertain positions.

Specifically, we perform an additional single forward pass on the batch sequences generated by ABD + ReCon, and select the final output sequence with the highest average confidence. This method achieves strong performance in terms of win rate and length-controlled (LC) win rate~\cite{alpacaeval_LC} compared to the semi-AR baseline.

\begin{table}[h]
\centering
\scriptsize
\caption{\textbf{Evaluation on open-ended generation tasks.} W and LC refer to Win rate and Length-Controlled Win rate~\cite{alpacaeval_LC}, respectively.}
\vspace{0.05in}
\label{tab:openended}

\resizebox{\columnwidth}{!}{%
\begin{tabular}{l|ccc|ccc|ccc|ccc}
\toprule

\multirow{2}{*}{\textbf{Method}}
& \multicolumn{3}{c|}{\textbf{Arena Hard Auto}}
& \multicolumn{3}{c|}{\textbf{MT Bench}}
& \multicolumn{3}{c|}{\textbf{Wiki}}
& \multicolumn{3}{c}{\textbf{Alpaca Eval}} \\

\cmidrule(lr){2-4}
\cmidrule(lr){5-7}
\cmidrule(lr){8-10}
\cmidrule(lr){11-13}

& W & LC & steps
& W & LC & steps
& W & LC & steps
& W & LC & steps \\

\midrule
\multicolumn{13}{c}{\textbf{LLaDA}} \\
\midrule

semi-AR
& 50.00 & 50.00 & 128
& 50.00 & 50.00 & 128
& 50.00 & 50.00 & 128
& 50.00 & 50.00 & 128 \\

ABD + ReCon (20 steps)
& 63.38 & 63.60 & 144.91
& 56.48 & 57.36 & 132.66
& 56.79 & 55.36 & 148.50
& 61.68 & 62.10 & 142.70 \\

\rowcolor{gray!15}
ABD + ReCon (30 steps)
& \textbf{69.11} & \textbf{69.15} & 154.91
& \textbf{60.13} & \textbf{62.46} & 142.66
& \textbf{65.59} & \textbf{64.54} & 158.50
& \textbf{68.70} & \textbf{69.68} & 152.70 \\

\midrule
\multicolumn{13}{c}{\textbf{DREAM}} \\
\midrule

semi-AR
& 50.00 & 50.00 & 128
& 50.00 & 50.00 & 128
& 50.00 & 50.00 & 128
& 50.00 & 50.00 & 128 \\

ABD + ReCon (20 steps)
& 52.68 & 55.08 & 142.04
& 54.67 & 54.36 & 124.40
& 55.31 & 54.72 & 147.05
& 53.97 & 53.14 & 135.93 \\

\rowcolor{gray!15}
ABD + ReCon (30 steps)
& \textbf{56.87} & \textbf{58.87} & 152.04
& \textbf{59.37} & \textbf{60.46} & 134.40
& \textbf{60.48} & \textbf{60.19} & 157.05
& \textbf{61.68} & \textbf{62.10} & 145.93 \\

\bottomrule
\end{tabular}%
}
\end{table}

Following prior work~\cite{fastandfluent}, we center our evaluation on AlpacaEval~\cite{alpacaeval_LC} with G-eval~\cite{G_eval}, which is known to have the highest alignment with human judgments, and assess open-ended generation performance across four benchmarks: AlpacaEval, MT-Bench~\cite{mt}, Wiki, and Arena-Hard-Auto~\cite{arena}.
The Wiki dataset consists of 500 Wikipedia entities randomly sampled from the test set of Mintaka~\cite{wiki_source}, with each entity prompted by an instruction requesting an explanation.
Responses are evaluated using the same metric as AlpacaEval, where the output under evaluation is compared against a reference output to measure the win rate. The reference outputs are generated using the semi-AR baseline.
We report G-eval results using \texttt{GPT-4o-mini} as the evaluator.

As shown in Table~\ref{tab:openended}, ABD + ReCon achieves a high win rate over the standard semi-AR baseline even on open-ended generation tasks, and this performance improves substantially as the number of full-space diffusion steps increases. This demonstrates that our method is effective not only for reasoning tasks but also for more flexible generation tasks.
\section{Further Wall-Clock Latency Measurement}\label{app:walltime}

\begin{table}[h]
\centering
\caption{\textbf{Wall-clock time comparison.}
Per-sample decoding time for semi-AR (top-2 unmasking at each step) and our method (ABD + ReCon).}
\vspace{0.05in}
\label{tab:time_speedup}
\begin{tabular}{l l l cc cc l}
\toprule
\multicolumn{2}{l}{Model} & Dataset & \multicolumn{2}{c}{Accuracy} & \multicolumn{2}{c}{Time (s)} & Speedup \\
\cmidrule(lr){4-5}\cmidrule(lr){6-7}
 &  &  & Top-2 & ABD + ReCon & Top-2 & ABD + ReCon &  \\
\midrule
\multirow{4}{*}{LLaDA} &  & GSM8K & 75.21 & 81.05 \accdelta{5.84} & 4.82 & 3.76 (-1.06) & 1.28$\times$ \\
 &  & ARC-C & 78.41 & 81.06 \accdelta{2.65} & 4.87 & 2.92 (-1.95) & 1.67$\times$ \\
 &  & TruthfulQA & 51.61 & 53.36 \accdelta{1.75} & 4.83 & 2.73 (-2.10) & 1.77$\times$ \\
 &  & MATH & 33.00 & 35.60 \accdelta{2.60} & 4.85 & 4.42 (-0.43) & 1.10$\times$ \\
\midrule
\multirow{4}{*}{Dream} &  & GSM8K & 69.45 & 78.39 \accdelta{8.94} & 3.71 & 3.21 (-0.50) & 1.16$\times$ \\
 &  & ARC-C & 81.31 & 87.88 \accdelta{6.57} & 3.70 & 2.93 (-0.77) & 1.26$\times$ \\
 &  & TruthfulQA & 51.02 & 59.50 \accdelta{8.48} & 3.71 & 2.72 (-0.99) & 1.36$\times$ \\
 &  & MATH & 29.00 & 38.00 \accdelta{9.00} & 3.71 & 3.60 (-0.11) & 1.03$\times$ \\
\bottomrule
\end{tabular}
\end{table}

\begin{table}[h]
\centering
\caption{\textbf{Wall-clock time comparison.}
Per-sample decoding time for KLASS and our method (ABD + ReCon).}
\vspace{0.05in}
\label{tab:klass_time_speedup}
\begin{tabular}{l l l cc cc l}
\toprule
\multicolumn{2}{l}{Model} & Dataset & \multicolumn{2}{c}{Accuracy} & \multicolumn{2}{c}{Time (s)} & Speedup \\
\cmidrule(lr){4-5}\cmidrule(lr){6-7}
 &  &  & KLASS & ABD + ReCon & KLASS & ABD + ReCon &  \\
\midrule
\multirow{4}{*}{LLaDA} &  & GSM8K & 79.38 & 81.05 \accdelta{1.67} & 4.66 & 3.76 (-0.90) & 1.24$\times$ \\
 &  & ARC-C & 77.99 & 81.06 \accdelta{3.07} & 3.88 & 2.92 (-0.96) & 1.33$\times$ \\
 &  & TruthfulQA & 49.12 & 53.36 \accdelta{4.24} & 4.04 & 2.73 (-1.31) & 1.48$\times$ \\
 &  & MATH & 32.00 & 35.60 \accdelta{3.60} & 5.68 & 4.42 (-1.26) & 1.29$\times$ \\
\midrule
\multirow{4}{*}{Dream} &  & GSM8K & 76.80 & 78.39 \accdelta{1.59} & 5.18 & 3.21 (-1.97) & 1.61$\times$ \\
 &  & ARC-C & 85.24 & 87.88 \accdelta{2.64} & 2.86 & 2.93 (+0.07) & 0.98$\times$ \\
 &  & TruthfulQA & 55.26 & 59.50 \accdelta{4.24} & 2.69 & 2.72 (+0.03) & 0.99$\times$ \\
 &  & MATH & 35.80 & 38.00 \accdelta{2.20} & 5.34 & 3.60 (-1.74) & 1.48$\times$ \\
\bottomrule
\end{tabular}
\end{table}

Table~\ref{tab:time_speedup} and Table~\ref{tab:klass_time_speedup} present the wall-clock latency of our full ABD + ReCon pipeline. Our approach achieves up to a 9.00\% performance improvement over the semi-AR baseline while being faster in latency (1.03$\times$ speedup), and consistently outperforms the state-of-the-art parallel decoding method KLASS~\cite{klass} across models and benchmarks, offering latency benefits in most cases and only minor overhead (1--2\%) in a few cases while still improving performance by up to 4.24\%.

\clearpage
\section{Difficulty of Stochastic Sampling in DLMs}\label{app:sampling_collpase}
For stochastic sampling in DLMs, prior work~\cite{gumbel, llada, klass} adds Gumbel noise to the logits for diversity. 
Let $\pi=(\pi_1,\dots,\pi_V)$ denote the original class probabilities over $V$ categories
($\pi_i \ge 0,\ \sum_{i=1}^V \pi_i = 1$). They draw Gumbel noise
$g_i \sim \mathrm{Gumbel}(0,1)$ independently for each class and sample
\begin{equation}
n=\arg\max_{i\in\{1,\dots,V\}}\left(\log \pi_i + g_i\right),
\label{eq:gumbel}
\end{equation}
where $n\in\{1,\dots,V\}$ is the sampled category (vocabulary) index. 
Because $g_i$ changes the token index and positions to be unmasked at each forward step, it enables generating diverse samples.

\begin{figure}[h]
    \centering
    \includegraphics[width=0.8\columnwidth]{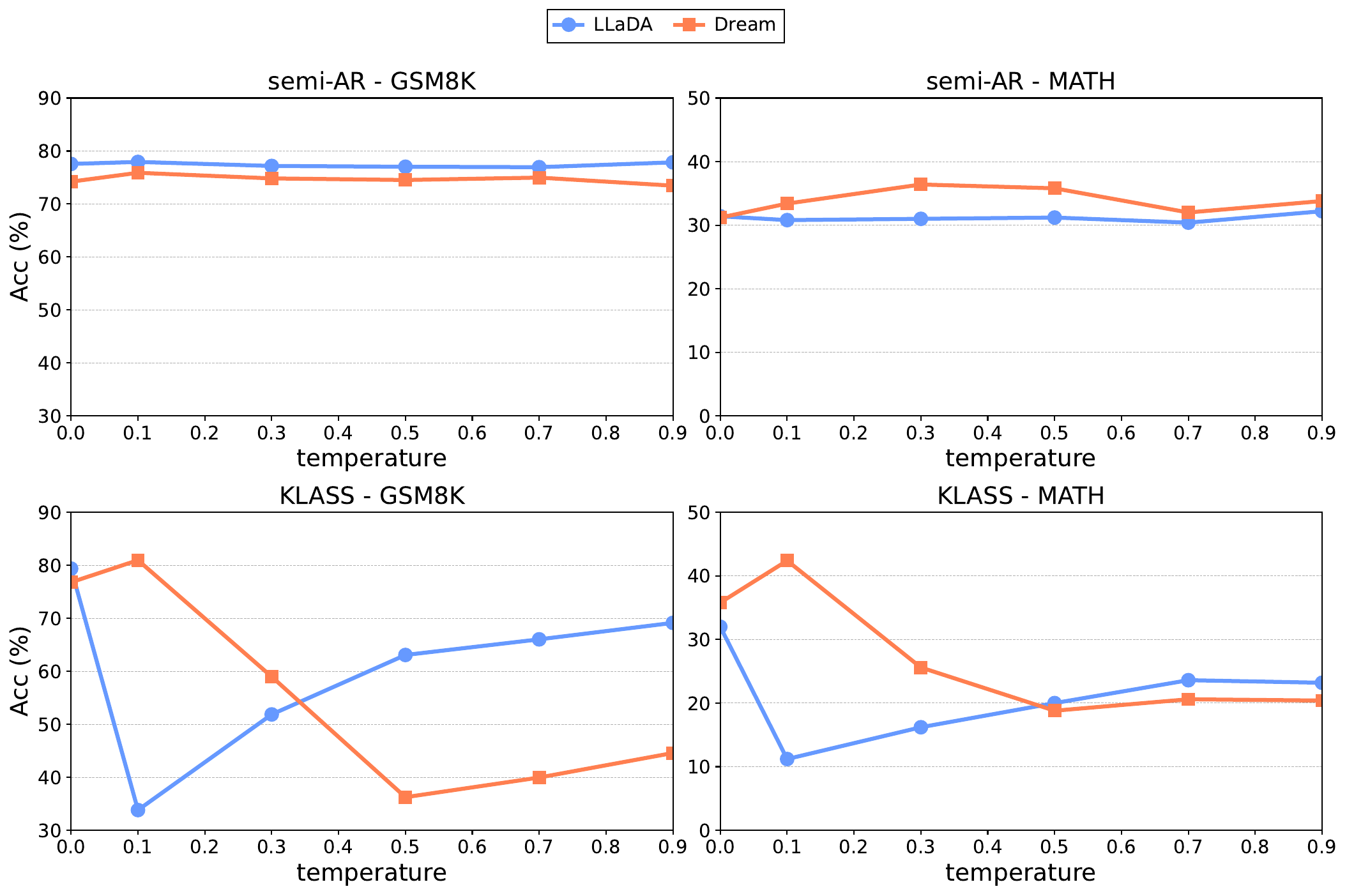}
    \caption{\textbf{Stochastic sampling collapse in SOTA parallel decoding.}
Any stochastic sampling strategies~\cite{llada,dream} lead to drastic performance degradation in state-of-the-art parallel decoding methods~\cite{klass}, while non-parallel semi-AR decoding remains stable.}
    \label{fig:temperature_collapse}
\end{figure}

Meanwhile, \citet{dream} simply promotes diversity using traditional sampling methods in ARMs, such as top-$p$ sampling \citep{holtzman2019curious}. 
However, these sampling strategies can cause collapse in DLMs; we observe that these strategies significantly degrade output quality even with one of the most recent state-of-the-art parallel decoding methods~\cite{klass} in our experiments (Figure~\ref{fig:temperature_collapse}). 
This issue arises from the “curse of parallel decoding”~\cite{fastdllmv1}: simultaneously unmasked multiple tokens are in fact sampled \textit{independently}, which can produce undesirable combinations. 
Prior sampling strategies inevitably accelerate this curse of parallel decoding, because they disrupt the model’s predictions \textit{independently} at each token position, thereby breaking fluent token combinations. 
In the end, any method that performs parallel decoding carries the risk of this kind of sampling collapse, meaning that with traditional sampling strategies it is difficult to obtain diversity in a stable way.

\section{Limitations}\label{limitations}
Due to limitations in computing power, we evaluated our method on widely used diffusion LLMs at the 7–8B scale, but evaluations at substantially larger scales are still lacking. In addition, our method introduces multiple modules and therefore involves a number of hyperparameters. Although we showed that our method operates robustly across a wide range of sweeps, there may still exist potentially better configurations.

Regarding the societal impact of this research, our method renoises the inference outputs of DLMs and generates robust and diverse candidates at low cost. If misused, this could lead to harm by enabling the mass production of fake content that is difficult to distinguish from authentic content. Therefore, to mitigate such risks, the development of sampling methods should be accompanied by ethical guidelines.
\clearpage

\section*{NeurIPS Paper Checklist}

\begin{enumerate}

\item {\bf Claims}
    \item[] Question: Do the main claims made in the abstract and introduction accurately reflect the paper's contributions and scope?
    \item[] Answer: \answerYes{} 
    \item[] Justification: The abstract and introduction of this paper clearly specify its contributions and scope: it presents a new decoding method for Diffusion Large Language Models (DLMs).

\item {\bf Limitations}
    \item[] Question: Does the paper discuss the limitations of the work performed by the authors?
    \item[] Answer: \answerYes{} 
    \item[] Justification: Section~\ref{limitations} is an independent section that discusses the limitations of this work.

\item {\bf Theory assumptions and proofs}
    \item[] Question: For each theoretical result, does the paper provide the full set of assumptions and a complete (and correct) proof?
    \item[] Answer: \answerNA{} 
    \item[] Justification: The motivation of this work is the mismatch between the theoretical learning objective in Eq.~\ref{eq:loss} and the current inference paradigm of Diffusion LLMs, and it addresses this problem primarily through empirical findings and comprehensive ablations.

    \item {\bf Experimental result reproducibility}
    \item[] Question: Does the paper fully disclose all the information needed to reproduce the main experimental results of the paper to the extent that it affects the main claims and/or conclusions of the paper (regardless of whether the code and data are provided or not)?
    \item[] Answer: \answerYes{} 
    \item[] Justification: The main experimental results can be reproduced by referring to the specific details in Section~\ref{sec:ReCon}, Section~\ref{experiments}, Appendix~\ref{appendix:algos}, and Appendix~\ref{appendix:hyperparameters}.

\item {\bf Open access to data and code}
    \item[] Question: Does the paper provide open access to the data and code, with sufficient instructions to faithfully reproduce the main experimental results, as described in supplemental material?
    \item[] Answer: \answerYes{} 
    \item[] Justification: We include access to the full code to reproduce the main experimental results.

\item {\bf Experimental setting/details}
    \item[] Question: Does the paper specify all the training and test details (e.g., data splits, hyperparameters, how they were chosen, type of optimizer) necessary to understand the results?
    \item[] Answer: \answerYes{} 
    \item[] Justification: The methods proposed in this work are training-free, and all details required for inference can be found in Section~\ref{sec:ReCon}, Section~\ref{experiments}, Appendix~\ref{appendix:algos}, and Appendix~\ref{appendix:hyperparameters}.

\item {\bf Experiment statistical significance}
    \item[] Question: Does the paper report error bars suitably and correctly defined or other appropriate information about the statistical significance of the experiments?
    \item[] Answer: \answerNo{} 
    \item[] Justification: Our evaluation focuses primarily on reasoning datasets and open-ended generation datasets. For the reasoning datasets, we use the full test sets with a fixed seed across all experiments, so the results are deterministic, reproducible, and unaffected by subsampling variance. For the open-ended generation experiments, we follow the evaluation protocol of prior work~\cite{fastandfluent}, as described in Appendix~\ref{app:openended}. As a result, statistical significance testing is not central to our evaluation setup.

\item {\bf Experiments compute resources}
    \item[] Question: For each experiment, does the paper provide sufficient information on the computer resources (type of compute workers, memory, time of execution) needed to reproduce the experiments?
    \item[] Answer: \answerYes{} 
    \item[] Justification: In Section~\ref{experiments}, we report the type of GPU used, latency, and peak memory usage.
    
\item {\bf Code of ethics}
    \item[] Question: Does the research conducted in the paper conform, in every respect, with the NeurIPS Code of Ethics \url{https://neurips.cc/public/EthicsGuidelines}?
    \item[] Answer: \answerYes{} 
    \item[] Justification: The research conducted in this paper conforms to the NeurIPS Code of Ethics in all respects. The work does not involve human subjects, sensitive personal data, privacy-invasive data collection, or applications that could reasonably be expected to cause direct harm.

\item {\bf Broader impacts}
    \item[] Question: Does the paper discuss both potential positive societal impacts and negative societal impacts of the work performed?
    \item[] Answer: \answerYes{} 
    \item[] Justification: We discuss this issue in Section~\ref{limitations}.
    
\item {\bf Safeguards}
    \item[] Question: Does the paper describe safeguards that have been put in place for responsible release of data or models that have a high risk for misuse (e.g., pre-trained language models, image generators, or scraped datasets)?
    \item[] Answer: \answerNA{} 
    \item[] Justification: The paper poses no such risks.

\item {\bf Licenses for existing assets}
    \item[] Question: Are the creators or original owners of assets (e.g., code, data, models), used in the paper, properly credited and are the license and terms of use explicitly mentioned and properly respected?
    \item[] Answer: \answerYes{} 
    \item[] Justification: All datasets used in this work are publicly available and available for research purposes. We use these benchmarks under their respective licenses or terms of use: GSM8K (MIT), MATH-500 (MIT), TruthfulQA (Apache-2.0), ARC-Challenge (CC-BY-SA-4.0), Arena-Hard-Auto (Apache-2.0), MT-Bench (Apache-2.0), Wiki from Mintaka (CC-BY-4.0), and AlpacaEval (CC-BY-NC-4.0 for the evaluation data; Apache-2.0 for the code). We also cite the corresponding papers.

\item {\bf New assets}
    \item[] Question: Are new assets introduced in the paper well documented and is the documentation provided alongside the assets?
    \item[] Answer: \answerNA{} 
    \item[] Justification: The paper does not release new assets.

\item {\bf Crowdsourcing and research with human subjects}
    \item[] Question: For crowdsourcing experiments and research with human subjects, does the paper include the full text of instructions given to participants and screenshots, if applicable, as well as details about compensation (if any)? 
    \item[] Answer: \answerNA{} 
    \item[] Justification: The paper does not involve crowdsourcing nor research with human subjects.

\item {\bf Institutional review board (IRB) approvals or equivalent for research with human subjects}
    \item[] Question: Does the paper describe potential risks incurred by study participants, whether such risks were disclosed to the subjects, and whether Institutional Review Board (IRB) approvals (or an equivalent approval/review based on the requirements of your country or institution) were obtained?
    \item[] Answer: \answerNA{} 
    \item[] Justification: The paper does not involve crowdsourcing nor research with human subjects.

\item {\bf Declaration of LLM usage}
    \item[] Question: Does the paper describe the usage of LLMs if it is an important, original, or non-standard component of the core methods in this research? Note that if the LLM is used only for writing, editing, or formatting purposes and does \emph{not} impact the core methodology, scientific rigor, or originality of the research, declaration is not required.
    \item[] Answer: \answerNA{} 
    \item[] Justification: The core method development in this research does not involve LLMs as any important, original, or non-standard components.

\end{enumerate}
\end{document}